\pdfoutput=1
\documentclass[10pt,twocolumn,letterpaper]{article}

\PassOptionsToPackage{table}{xcolor}

\usepackage[pagenumbers]{cvpr} %

\newcommand{\method}{URefSR\xspace}

\usepackage{tikz}
\usetikzlibrary{arrows.meta,positioning,calc,fit,backgrounds}
\usepackage{fontawesome5}
\newcommand{\frz}{\textcolor[HTML]{6C8EBF}{\faSnowflake}}  %
\newcommand{\hot}{\textcolor{orange!85!red}{\faFire}}       %
\usepackage{pifont}
\newcommand{\cmark}{\textcolor{green!55!black}{\ding{51}}}
\newcommand{\xmark}{\textcolor{red!75!black}{\ding{55}}}

\newcommand{\refnull}{\varnothing}
\newcommand{\lfm}{\ell_{\mathrm{FM}}}

\newcommand{\rawd}{\Delta_{\mathrm{raw}}}
\newcommand{\dhat}{\widehat{\Delta}}

\DeclareMathOperator{\Dec}{Dec}
\DeclareMathOperator{\Enc}{Enc}
\DeclareMathOperator{\LPIPS}{LPIPS}

\usepackage{amsmath,amssymb,amsbsy,amsfonts}
\usepackage{amsthm}
\usepackage{aliascnt}
\usepackage{graphicx}
\usepackage{xcolor}
\usepackage{algorithm}
\usepackage{algorithmic}
\usepackage{subcaption}
\usepackage{wrapfig}
\usepackage{enumitem}
\usepackage{multirow}
\usepackage[table]{xcolor}

\newaliascnt{proposition}{theorem}
\newtheorem{proposition}[proposition]{Proposition}
\aliascntresetthe{proposition}

\newaliascnt{lemma}{theorem}

\aliascntresetthe{lemma}

\newaliascnt{corollary}{theorem}

\aliascntresetthe{corollary}

\newaliascnt{definition}{theorem}

\aliascntresetthe{definition}

\newaliascnt{assumption}{theorem}

\aliascntresetthe{assumption}

\newaliascnt{remark}{theorem}

\aliascntresetthe{remark}

\newcommand{\E}{\operatorname{\mathbb{E}}}

\DeclareMathOperator*{\argmax}{\text{arg~max}}

\newcommand{\KL}{\mathrm{KL}}

\newcommand{\jc}[1]{#1}

\newcommand{\calL}{\mathcal{L}}

\newcommand{\calN}{\mathcal{N}}

\definecolor{lblueclr}{HTML}{EFF7FE}

\definecolor{cvprblue}{rgb}{0.21,0.49,0.74}
\usepackage[pagebackref,breaklinks,colorlinks,allcolors=cvprblue]{hyperref}

\def\confName{CVPR}
\def\confYear{2027}

\title{Use What Helps, Ignore What Doesn't:\\Utility-Aware One-Step Diffusion for Reference-Based Super-Resolution}

\author{%
Jiachen Jiang$^{1,*}$\quad
Tianyu Ding$^{4,*,\dagger}$\quad
Jinxin Zhou$^{4}$\quad
Huminhao Zhu$^{1}$\\
Zhao-Yang Wang$^{2}$\quad
Junhua Liu$^{3}$\quad
Zhihui Zhu$^{1}$\quad
Luming Liang$^{4,\dagger}$\\[0.5em]
$^{1}$The Ohio State University\quad
$^{2}$Temple University\quad
$^{3}$University of Southern California\quad
$^{4}$Microsoft
}

\begin{document}
\twocolumn[{%
\renewcommand\twocolumn[1][]{#1}%
\maketitle
\begin{center}
\vspace{-1.6em}
\includegraphics[width=\textwidth]{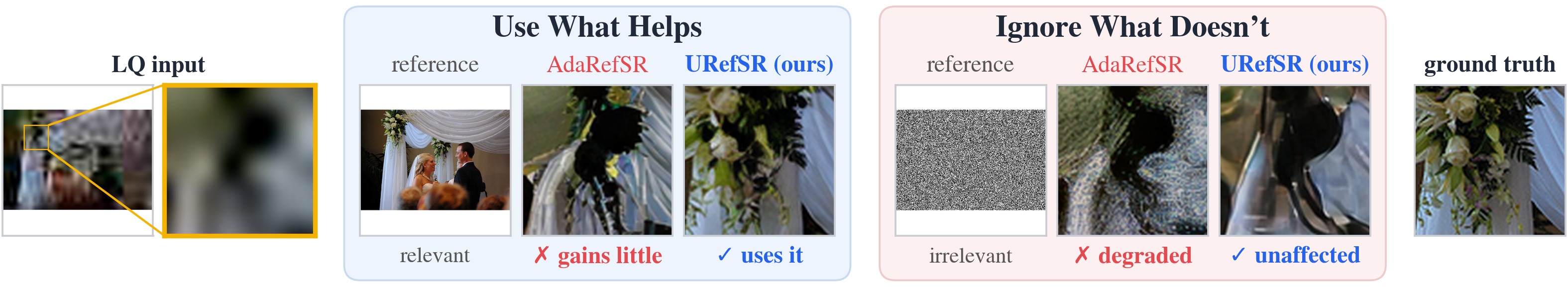}
\captionof{figure}{Reference-based super-resolution restores a low-quality (LQ) input with a reference image, which may show the same scene (relevant) or be an unrelated distractor (irrelevant). Prior methods such as AdaRefSR~\cite{adarefsr2026} gain little from a relevant reference and are degraded by an irrelevant one. \method (ours) uses the detail of a relevant reference and is unaffected by an irrelevant one.}
\label{fig:front}
\vspace{0.1em}
\end{center}
}]
\iftoggle{cvprfinal}{%
\begingroup
\renewcommand\thefootnote{}%
\footnotetext{$^{*}$Equal contribution.\quad $^{\dagger}$Corresponding authors.}%
\endgroup
}{}
\begin{abstract}
Reference-based super-resolution (RefSR) restores a low-quality (LQ) image with an auxiliary reference image. In practice, references are often retrieved and vary in relevance, and some are unrelated distractors. \jc{Existing RefSR methods handle such references poorly: they gain little from relevant references, even from the ground truth itself, and irrelevant references degrade the diffusion-based ones. We call this failure \emph{reference collapse} and quantify it with \emph{reference utility}, the relative output quality change that the reference brings.} A RefSR model should instead gain more from a more relevant reference and completely ignore an irrelevant one. Our \emph{utility-aware training} \jc{takes one expectation--maximization step: it trains every target with the candidate reference that most lowers the model's denoising loss. The model thus selects its own training references and needs no labels of which candidates are relevant. The output of our one-step model \method improves as the reference becomes more relevant and is not degraded by irrelevant references. Across four RefSR benchmarks, it also outperforms state-of-the-art methods on most metrics.}
\end{abstract}

\section{Introduction}
\label{sec:intro}

Single-image super-resolution (SISR) is ill-posed: many high-quality (HQ) images match the same low-quality (LQ) input, so a SISR model can only guess the missing detail from its learned prior. \jc{Reference-based super-resolution (RefSR) instead recovers this detail from an auxiliary reference image, which is typically HQ.} Most RefSR methods assume a relevant reference, one that shows the same content as the input, and their benchmarks pair each input with references chosen to match it~\cite{zhang2019srntt,jiang2021c2matching}. In practice, a relevant reference often does not exist or is hard to find: references retrieved from the web or a photo collection vary in relevance, and some are unrelated distractors~\cite{guo2024refir,lee2025irag,rasr,adarefsr2026}.

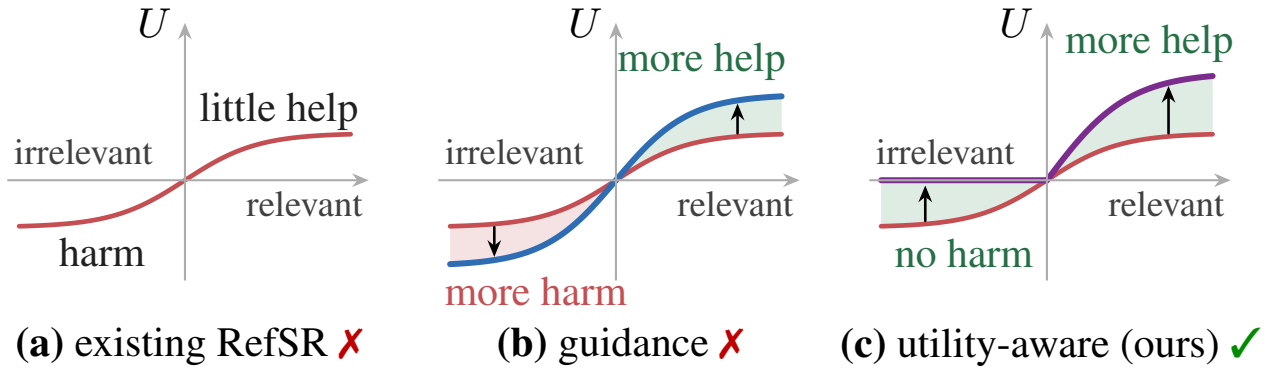
\begin{figure}[t]
\centering
\resizebox{\columnwidth}{!}{%
\begin{tikzpicture}[x=0.93cm,y=0.93cm,font=\footnotesize,>={Stealth[length=3.2pt,width=2.6pt]},line cap=round,line join=round,
  declare function={prior(\x)=0.34*tanh(1.9*\x); cfg(\x)=0.62*tanh(1.9*\x); ours(\x)=0.78*tanh(1.7*\x);}]
\definecolor{priorc}{HTML}{C44E52}\definecolor{cfgc}{HTML}{2E6DB4}\definecolor{oursc}{HTML}{7B2D8E}
\definecolor{goodc}{HTML}{2E8B57}\definecolor{badc}{HTML}{C44E52}
\tikzset{axes/.style={gray!65,line width=0.4pt},
  base/.style={priorc,line width=0.9pt},%
  main/.style={line width=1.15pt},
  gain/.style={fill=goodc,fill opacity=0.16},
  loss/.style={fill=badc,fill opacity=0.16},
  chg/.style={->,line width=0.5pt,shorten >=0.6pt,shorten <=0.6pt}}
\newcommand{\utilpanel}[3]{%
  \begin{scope}[xshift=#1cm]
    #2
    \draw[axes,->] (-1.28,0) -- (1.33,0);
    \draw[axes,->] (0,-0.72) -- (0,1.14) node[left=-1pt,black,font=\footnotesize] {$U$};
    \node[font=\scriptsize,gray!50!black,anchor=south west,inner sep=1pt] at (-1.28,0.07) {irrelevant};
    \node[font=\scriptsize,gray!50!black,anchor=north east,inner sep=1pt] at (1.33,-0.03) {relevant};
    \node[anchor=north,inner sep=1pt] at (0.03,-1.02) {#3};
  \end{scope}}
\utilpanel{0}{
  \draw[base] plot[domain=-1.2:1.2,samples=80] (\x,{prior(\x)});
  \node[font=\footnotesize,gray!25!black] at (-0.6,-0.52) {harm};
  \node[font=\footnotesize,gray!25!black] at (0.68,0.5) {little help};
}{\textbf{(a)} existing RefSR \xmark}
\utilpanel{2.9}{
  \fill[loss] plot[domain=-1.2:0,samples=40] (\x,{cfg(\x)}) -- plot[domain=0:-1.2,samples=40] (\x,{prior(\x)}) -- cycle;
  \fill[gain] plot[domain=0:1.2,samples=40] (\x,{cfg(\x)}) -- plot[domain=1.2:0,samples=40] (\x,{prior(\x)}) -- cycle;
  \draw[base] plot[domain=-1.2:1.2,samples=80] (\x,{prior(\x)});
  \draw[main,cfgc] plot[domain=-1.2:1.2,samples=80] (\x,{cfg(\x)});
  \draw[chg] (-0.88,{prior(-0.88)}) -- (-0.88,{cfg(-0.88)});
  \draw[chg] (0.88,{prior(0.88)}) -- (0.88,{cfg(0.88)});
  \node[font=\footnotesize,badc] at (-0.58,-0.8) {more harm};
  \node[font=\footnotesize,goodc!80!black] at (0.62,0.86) {more help};
}{\textbf{(b)} guidance \xmark}
\utilpanel{5.8}{
  \fill[gain] plot[domain=-1.2:0,samples=40] (\x,{prior(\x)}) -- (-1.2,0) -- cycle;
  \fill[gain] plot[domain=0:1.2,samples=40] (\x,{ours(\x)}) -- plot[domain=1.2:0,samples=40] (\x,{prior(\x)}) -- cycle;
  \draw[base] plot[domain=-1.2:1.2,samples=80] (\x,{prior(\x)});
  \draw[main,oursc] (-1.2,0) -- (0,0) plot[domain=0:1.2,samples=60] (\x,{ours(\x)});
  \draw[chg] (-0.88,{prior(-0.88)}) -- (-0.88,-0.015);
  \draw[chg] (0.88,{prior(0.88)}) -- (0.88,{ours(0.88)});
  \node[font=\footnotesize,goodc!80!black] at (-0.6,-0.53) {no harm};
  \node[font=\footnotesize,goodc!80!black] at (0.74,0.99) {more help};
}{\textbf{(c)} utility-aware (ours) \cmark}
\end{tikzpicture}}
\caption{\textbf{Reference utility curves} \jc{(schematic)}\textbf{.} Utility is the relative output quality change when the reference is added to the LQ input. (a)~Existing methods show reference collapse: they gain little from relevant references and are degraded by irrelevant ones. (b)~Classifier-free guidance \jc{scales every reaction, the degradation together with the gain}. (c)~\mbox{\method} approaches the target utility curve \jc{without guidance}: zero for irrelevant references and increasing with relevance. }
\label{fig:teaser}
\vspace{-1.8em}
\end{figure}

\jc{We observe that existing RefSR methods barely improve as the reference becomes more relevant, even when the reference is the ground truth itself. This observation raises a natural question: how well do these methods use their reference? To answer it, we define \emph{reference utility} as the relative output quality change when the reference is added to the LQ input.} Utility is positive when the reference improves the output, zero when the model ignores the reference and negative when the reference degrades it. \jc{Utility reveals \emph{reference collapse} in both matching-based~\cite{jiang2021c2matching,cao2022datsr} and diffusion-based methods~\cite{guo2024refir,adarefsr2026}: their output follows their own prior instead of the reference, so they gain little from relevant references (\cref{fig:teaser}(a)).} Irrelevant references even degrade the output of the diffusion-based methods.

Since the reference is a condition of the diffusion model, the standard way to strengthen this condition is classifier-free guidance (CFG)~\cite{ho2022cfg}. CFG runs the model twice, with and without the reference, and scales the difference between the predictions by a global factor. \jc{This factor strengthens the reaction of the model to every reference alike, so it cannot raise the utility of relevant references without making irrelevant ones more harmful (\cref{fig:teaser}(b)).} The target utility curve is zero for irrelevant references, so that the output falls back to the SISR result, and increases with relevance (\cref{fig:teaser}(c)). We therefore ask:

\textit{Can a RefSR model judge the relevance of its reference by itself, gaining more from a more relevant reference and completely ignoring an irrelevant one?}

To reach this target, we propose \emph{utility-aware training}. Every training target comes with $M$ candidate references of unknown usefulness, so we treat which candidate is useful as a latent variable and maximize the likelihood of the target by expectation--maximization (EM). \jc{The E-step} picks the candidate whose presence lowers the current model's denoising loss the most, which is the candidate of highest utility, and the M-step retrains the model on these picks. In practice, we run \jc{one EM step in two stages:} Stage~1 trains with random candidates, and Stage~2 trains every target with the candidate that the frozen Stage-1 model scores highest. \jc{Training needs no labels of which candidates are relevant, and the trained model needs no guidance (\cref{sec:why}): inference uses} neither the scores nor a second network pass.

We apply this procedure to \method, a one-step diffusion transformer that takes the reference as extra tokens in its joint attention. \jc{We train it on album photos from YFCC100M.} Our contributions are as follows.
\begin{itemize}
\item \textbf{Reference utility.} \jc{We define the metric as the gain of a RefSR model over its own output without the reference, and it reveals the} reference collapse in existing diffusion RefSR under real-world degradation.
\item \textbf{Utility-aware training.} We cast the choice among unlabeled candidate references as a latent-variable problem\jc{, and one EM step motivates} a two-stage procedure in which the model scores its own candidates by their loss gap and needs no relevance labels.
\item \textbf{\method}, the first RefSR model that approaches the target utility curve. \jc{Its output improves with every relevance level of the reference and is not degraded by irrelevant references. Across four RefSR benchmarks, it outperforms state-of-the-art methods on most metrics.}
\end{itemize}

\section{\jc{Related work}}
\label{sec:related}

\begin{figure*}[t]
\centering
\includegraphics[width=\textwidth]{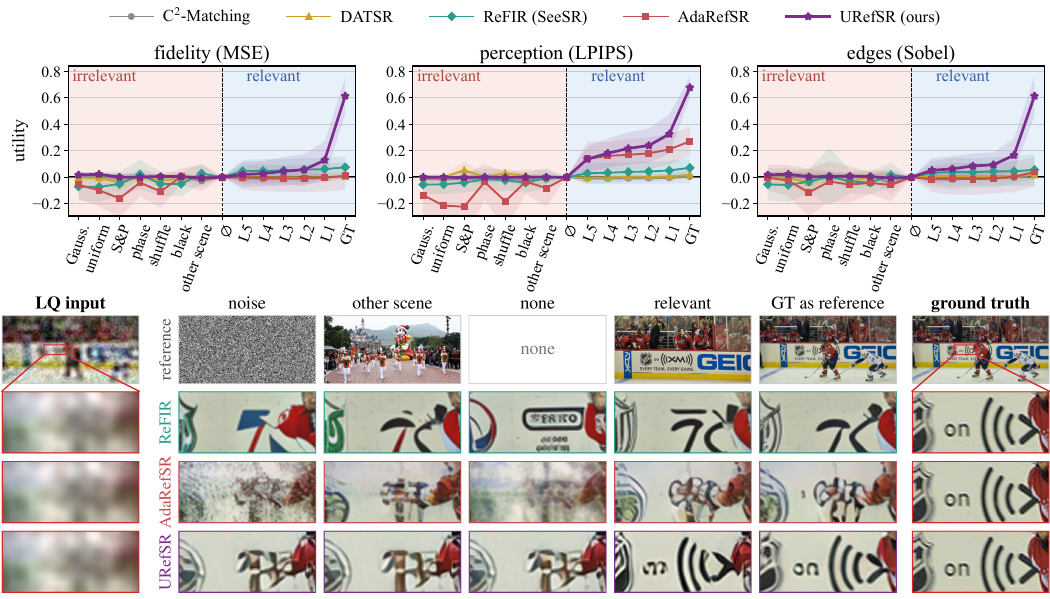}
\caption{\textbf{Reference collapse} on CUFED5. Top: utility (\cref{eq:utility}) from irrelevant references over the CUFED5 levels L5--L1 to the ground truth (GT)\jc{, with $\pm1$ std bands over the images}. Relevant references help prior methods little and irrelevant ones can degrade them, whereas \method gains with relevance and is unaffected by irrelevant references. \jc{Bottom: an example where ReFIR and AdaRefSR miss the logo with every reference. \method ignores both irrelevant references and draws the logo from the relevant one and the GT.}}
\label{fig:collapse}
\end{figure*}

Multi-step~\cite{wang2024stablesr,lin2024diffbir,yang2024pasd,wu2024seesr,yu2024supir,sun2024coser} and one-step~\cite{wang2024sinsr,wu2024osediff,zhang2024s3diff,sun2025pisasr,dong2025tsdsr,lin2025hypir,wu2025omgsr} diffusion SR methods restore real-world images with the prior of a text-to-image model~\cite{rombach2022ldm}, but the prior adds plausible structures that are absent from the scene~\cite{guo2024refir,adarefsr2026}. RefSR adds a reference as the missing constraint. Our work differs from prior work in three respects.

First, prior RefSR methods are designed for a reference that helps. Matching-based methods transfer the textures that they match between the LQ input and the reference~\cite{zheng2018crossnet,zhang2019srntt,yang2020ttsr,lu2021masasr,jiang2021c2matching,xia2022amsa,cao2022datsr,zhang2022rrsr,zhang2023lmr}, so they fail once real-world degradation breaks the matching. Diffusion-based methods condition the prior on the reference~\cite{guo2024refir,adarefsr2026,shi2025triflowsr,yu2026graftsr,hsiao2024refldm,zhang2024instantrestore}, and retrieval-based methods find the reference automatically~\cite{lee2025irag,lee2026real,rasr}. \jc{Contemporaneous work lets a multimodal agent search the web for references~\cite{deng2026worldsr}, akin to agentic restoration~\cite{zhu2025agenticir}.} AdaRefSR~\cite{adarefsr2026} addresses unreliable references by gating the reference with its estimated correlation to the LQ input, \jc{yet irrelevant references still degrade its output.} We instead train the model itself to use or ignore its reference, without a gate or relevance labels.

Second, prior work measures reference use \jc{by the output quality at graded reference levels~\cite{zhang2019srntt} or} indirectly: by removing or perturbing the reference~\cite{lee2025irag,shi2025triflowsr,lee2026real,dai2026refsradv}, by attention maps~\cite{lee2026real} or by the similarity between output and reference~\cite{xue2026livemoments,yu2026graftsr}. \jc{The former also reflects the backbone, and the latter} show that the output changes with the reference, but not whether the change brings the output closer to the ground truth. \jc{Reference utility isolates this gain, as the relative quality change that the reference brings.}

Third, guidance~\cite{dhariwal2021beatgans,ho2022cfg} strengthens the reference at sampling time \jc{by a global factor}, so it amplifies harmful reactions along with helpful ones (\cref{fig:teaser}(b)). We act at training time instead, where a restorer learns to ignore its reference~\cite{chong2025copyornot}. Like retrieval-augmented language models~\cite{guu2020realm,lewis2020rag,sachan2021emdr,izacard2023atlas,shi2024replug} and multiple-instance learning~\cite{dietterich1997mil,andrews2002misvm}, we treat the useful candidate as a latent variable, and we rank the candidates by the drop in the model's denoising loss~\cite{kingma2021vdm,song2021mle,kingma2023elbo}.

\section{\jc{Reference utility}}
\label{sec:utility}

\subsection{Definition}
\label{sec:utility-def}
Reference utility measures how much the reference reduces a model's error, relative to the error of the same model without the reference. Let $G_\theta(y,R)$ be the output of a RefSR model for LQ input $y$ and reference $R$, and let $x$ be the ground truth. The \emph{null branch} $G_\theta(y,\refnull)$ is the output of the same model without the reference. For a distance \jc{$d$}, the reference utility is
\begin{equation}
U_d(R)\;=\;1-\frac{d\big(G_\theta(y,R),\,x\big)}{d\big(G_\theta(y,\refnull),\,x\big)} .
\label{eq:utility}
\end{equation}
We use pixel MSE for fidelity, LPIPS~\cite{zhang2018lpips} for perception, and the MSE of the Sobel gradient magnitudes of the luma channel for edges. \jc{We report the mean of the per-image utility over the test set.}

Utility is the fraction of the null-branch error that the reference removes. $U_d(R)>0$ means that the reference improved the output, $U_d(R)<0$ that it made the output worse, and $U_d(R)\approx0$ that the model ignored it. \jc{The ratio normalizes each method by the error of its own null branch, so utility compares what methods with different backbones gain from the reference.} Utility has a ceiling: $U_d\le1$, with equality if and only if $G_\theta(y,R)=x$. The ground truth as the reference ($R=x$) is therefore an \emph{oracle}: a model that cannot use the ground truth cannot use any reference.

\begin{figure*}[t]
\centering
\resizebox{\textwidth}{!}{\input{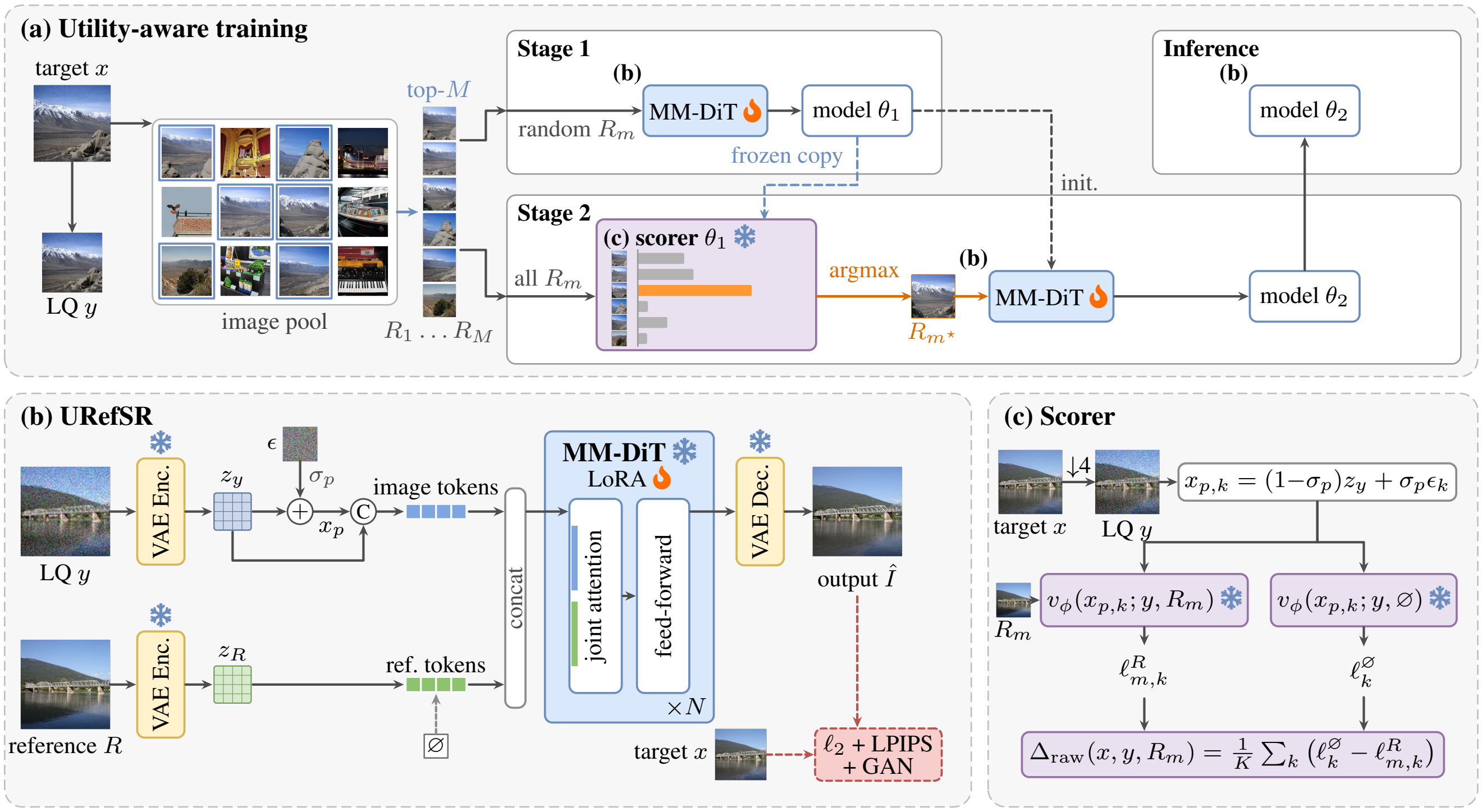}}
\caption{\textbf{Utility-aware training and \method.} (a)~Each training target retrieves its $M$ candidates from an unlabeled image pool. Stage~1 trains the model (b) with a random candidate per target. Its frozen copy, the scorer (c), ranks the candidates of every target by their loss gap, once. Stage~2 starts from the Stage-1 model and trains every target with its top candidate, which \jc{the null token replaces with probability $p_\refnull$}. Inference runs the model once with the given reference. (b)~\method appends reference tokens, or a learned null token $\varnothing$, to the joint attention of every MM-DiT block. (c)~The score of a candidate is the loss gap between the two branches of the frozen Stage-1 model on shared noise (\cref{eq:draw}). \frz~frozen, \hot~trainable.}
\label{fig:arch}
\end{figure*}

\subsection{\jc{Diagnosis: reference collapse}}
\label{sec:collapse}
We apply the reference sweep (\cref{fig:collapse}) to four methods under real-world $\times4$ degradation. Two are matching-based, C$^2$-Matching~\cite{jiang2021c2matching} and DATSR~\cite{cao2022datsr}, and two are diffusion-based, ReFIR~\cite{guo2024refir} on SeeSR and AdaRefSR~\cite{adarefsr2026}. Each method withholds the reference in its own way as its \mbox{null branch (\cref{sec:supp-utility})}.

The sweep contains seven irrelevant references. Three are noise images: salt-and-pepper (S\&P), uniform and Gaussian noise. Two scramble the ground truth by shuffling its pixels (shuffle) or randomizing its Fourier phase (phase). The other two are \jc{the ground truth of another test image (other scene)} and a black image. The sweep also contains the five CUFED5 references from L5 (least relevant) to L1 (most relevant), \mbox{and the oracle}.

\noindent\textbf{O1: Relevant references barely help.} In fidelity and edge utility, every method stays between $-0.02$ and $0.06$ at all five levels, and the oracle raises utility to at most $0.07$. Only the perceptual utility of AdaRefSR grows markedly with relevance, from $0.14$ at L5 to $0.21$ at L1 and $0.27$ at the oracle. \jc{In \cref{fig:collapse}, AdaRefSR misses the logo \mbox{with every reference}.}

\noindent\textbf{O2: Irrelevant references hurt.} For AdaRefSR, the salt-and-pepper reference lowers perceptual utility to $-0.22$ and fidelity utility to $-0.16$. This harm occurs although AdaRefSR gates its reference attention by an estimate of the LQ--reference correlation~\cite{adarefsr2026}. The reference pathway is therefore active, but it injects content that is not \mbox{in the reference}.

We call O1 and O2 together \emph{reference collapse}: the output follows the generative prior instead of the reference. Collapse resembles posterior collapse in variational autoencoders~\cite{bowman2016vae} and shortcut learning~\cite{geirhos2020shortcut}. In each case, a network ignores information that it does not need to lower \mbox{its training loss}.

\section{\jc{Utility-aware training}}
\label{sec:method}

\jc{Collapse is learned during training: a model ignores a reference that it does not need to lower its loss (\cref{sec:collapse}). We therefore train every target with the reference that lowers its loss the most, which with retrieved references is a choice among its candidates. \Cref{sec:problem,sec:em,sec:scores} motivate this choice, and \cref{sec:impl,sec:arch} give the algorithm and the model.}

\subsection{\jc{Problem formulation}}
\label{sec:problem}
We want a conditional model $p_\theta(x\mid y,R)$ of the HQ image $x$ given the LQ input $y$ and one reference $R$, because \method takes one reference at inference. In retrieval-based RefSR, every training target comes with $M$ candidates $R_1,\dots,R_M$ from an image pool, retrieved by global similarity and without relevance labels~\cite{lee2025irag,lee2026real,rasr}. Some candidates show the same scene as the target, but many are look-alikes that share only the category or the layout (\cref{fig:arch}(a)). If we knew the index $m^\star$ of the candidate that shares content with $x$, we would train on the pair $(x,y,R_{m^\star})$, as curated datasets do with their most similar reference. Standard training draws a candidate uniformly instead, so it fits $x$ under every candidate alike\jc{, and the look-alikes, half of the candidates in our pool (\cref{sec:supp-nolabels}), dilute the useful one.} What is missing is the index $m^\star$.

\subsection{\jc{Candidate selection by EM}}
\label{sec:em}
\label{sec:tilt}
\label{sec:wfm}
We treat $m^\star$ as a latent variable with a uniform prior. \jc{With $R_{1:M}=(R_1,\dots,R_M)$,} the likelihood of a target is then the mixture
\begin{equation}
\log p_\theta(x\mid y,R_{1:M})=\log\frac1M\sum_{m=1}^{M}p_\theta(x\mid y,R_m),
\label{eq:mix}
\end{equation}
and the standard way to maximize a likelihood with a latent variable is expectation--maximization (EM)~\cite{dempster1977em,neal1998em}. The E-step computes the posterior of the index under the current model $\theta_1$,
\begin{equation}
\gamma_m=\frac{p_{\theta_1}(x\mid y,R_m)}{\sum_{j=1}^{M}p_{\theta_1}(x\mid y,R_j)},
\label{eq:post}
\end{equation}
which asks which candidate best explains the target in the eyes of the current model. The M-step retrains the model with candidates drawn from this posterior. Hard EM takes the argmax instead~\cite{celeux1992cem}, so every target trains with the candidate that the current model finds most useful, as multiple-instance learning does with bags that hold one unknown positive instance~\cite{dietterich1997mil,andrews2002misvm}. \jc{We run a single approximate step (\cref{sec:scores}) and take from EM its selection rule: the hard E-step} needs only the order of the candidates within a target.

Dividing numerator and denominator of \cref{eq:post} by $p_{\theta_1}(x\mid y)$, the likelihood without a reference, shows that the posterior depends on each candidate only through the model's value of
\begin{equation}
r(x,R;y)=\frac{p(x\mid y,R)}{p(x\mid y)},
\label{eq:ratio}
\end{equation}
the \emph{utility ratio}: how much more probable the reference makes the target. An irrelevant reference has $r=1$, and $\log r$ is the error that the reference removes under the negative log-likelihood, so the E-step ranks candidates by utility.

\subsection{\jc{Scores from denoising losses}}
\label{sec:scores}
\label{sec:weights}
A rectified-flow model~\cite{lipman2023flow,liu2023rectified,esser2024sd3} has no closed-form likelihood, but its denoising loss bounds it. For \jc{the clean latent $x$ of the HQ image}, noise $\epsilon\sim\calN(0,I)$ and $x_t=(1-t)\,x+t\,\epsilon$ with $t\in[0,1]$, a conditional velocity model $v_\theta$ minimizes
\begin{equation}
\lfm(\theta;x,y,R,t,\epsilon)=\big\|v_\theta(x_t,t;y,R)-(\epsilon-x)\big\|_2^2 ,
\label{eq:fm}
\end{equation}
and a time-weighted integral of this loss upper-bounds $-\log p(x)$ with the same constant for the reference branch and the null branch~\cite{kingma2021vdm,song2021mle,kingma2023elbo,lipman2024guide}. The difference of the two losses therefore estimates $\log r$\jc{~\cite{li2023diffusionclassifier,clark2023zeroshot}} (\cref{fig:arch}(c)), and it is the error reduction that defines utility (\cref{eq:utility}), measured with the training loss. We evaluate both branches $c\in\{R,\refnull\}$ on $K=8$ shared noises $\{\epsilon_k\}$ and average the difference, the \emph{loss gap}
\begin{equation}
\rawd(x,y,R)=\frac1K\sum_{k=1}^{K}\big(\ell^{\refnull}_k-\ell^{R}_k\big), \label{eq:draw}
\end{equation}
where $\ell^{c}_k$ is the squared error of the one-step prediction of our model from the LQ latent (\cref{sec:supp-scorer}). Motivated by the hard-EM selection rule, we use this as a practical surrogate score to rank candidate references for each target. The effectiveness of this score is supported in \cref{sec:ablation}.

\subsection{\jc{Implementation: two-stage training}}
\label{sec:impl}
\Cref{alg:train} summarizes the procedure. Stage~1 trains with a uniformly drawn candidate for every target, as standard practice does. It is diluted, but it is the current model that the E-step needs, and its ranking already separates same-album candidates from look-alikes better than the retrieval similarity (\cref{sec:supp-nolabels}). Its frozen copy, the scorer $v_\phi$ \jc{($\phi=\theta_1$)}, computes the loss gap of every candidate once.

Stage~2 continues from Stage~1 and trains every target with its highest-scoring candidate. \jc{We drop the reference} with probability $p_\refnull=0.15$ so that the null branch stays trained. Inference uses neither the scorer nor the scores. The soft variants of \cref{sec:ablation} draw candidates in proportion to $\exp(\beta\dhat)$ with calibrated scores $\dhat$ (\cref{sec:supp-scorer}).

\begin{algorithm}[t]
\caption{Utility-aware training of \method}
\label{alg:train}
\begin{algorithmic}[1]
\REQUIRE targets $x_i$ with LQ inputs $y_i$; an unlabeled image pool; $M$, $K$, $p_\refnull$
\STATE \textbf{Retrieve:} for every target, the $M$ most similar pool crops $\{R_{i,m}\}_{m=1}^{M}$, excluding its own photo
\STATE \textbf{Stage 1:} train $\theta$ with a uniformly drawn candidate per target, replaced by $\refnull$ w.p.\ $p_\refnull$; freeze a copy as the scorer $v_\phi$
\STATE \textbf{Score once:} for every target, draw $K$ shared noises, evaluate the null branch once and every candidate, and set $m_i^\star=\argmax_m\rawd(x_i,y_i,R_{i,m})$ by \cref{eq:draw}
\STATE \textbf{Stage 2:} continue $\theta$ from Stage~1
\FOR{each mini-batch of targets}
  \STATE $R_i\leftarrow R_{i,m_i^\star}$ (hard selection)
  \STATE replace $R_i$ by $\refnull$ w.p.\ $p_\refnull$
  \STATE one-step prediction $\hat I_i$ by \cref{eq:onestep}; update $\theta$ with the losses of \cref{eq:total}
\ENDFOR
\STATE \textbf{Inference:} one evaluation of \cref{eq:onestep} with the given reference; no scorer, no guidance
\end{algorithmic}
\end{algorithm}

\begin{table*}[t]
\centering
\footnotesize
\setlength{\tabcolsep}{4.7pt}%
\caption{\jc{\textbf{Comparison with all baselines on CUFED5 with the L1 reference}} (real-world $\times4$, $n=126$). \jc{$U_{\mathrm{MSE}}$, $U_{\mathrm{LPIPS}}$ and $U_{\mathrm{Sobel}}$ are the utilities of the L1 reference for fidelity, perception and edges (\cref{eq:utility})}. Best in \textbf{bold}, second best \underline{underlined}.}
\label{tab:cufed5}

\begin{tabular}{@{}lcccccccccccc@{}}
\toprule
Method & Ref & Steps & PSNR$\uparrow$ & SSIM$\uparrow$ & LPIPS$\downarrow$ & FID$\downarrow$ & NIQE$\downarrow$ & MUSIQ$\uparrow$ & CLIPIQA$\uparrow$ & \jc{$U_{\mathrm{MSE}}\uparrow$} & $U_{\mathrm{LPIPS}}\uparrow$ & \jc{$U_{\mathrm{Sobel}}\uparrow$} \\
\midrule
C$^2$-Matching~\cite{jiang2021c2matching} & \cmark & 1 & \textbf{21.02} & 0.5303 & 0.8040 & 292.59 & 9.5425 & 16.89 & 0.1227 & \jc{0.00} & 0.00 & \jc{0.00} \\
DATSR~\cite{cao2022datsr} & \cmark & 1 & \textbf{21.02} & 0.5306 & 0.8071 & 292.77 & 9.6305 & 16.87 & 0.1269 & \jc{0.00} & 0.01 & \jc{0.01} \\
\midrule
Real-ESRGAN~\cite{wang2021realesrgan} & \xmark & 1 & 20.31 & \underline{0.5543} & 0.3697 & 175.91 & 3.8861 & 64.71 & 0.4214 & \jc{--} & -- & \jc{--} \\
S3Diff~\cite{zhang2024s3diff} & \xmark & 1 & 20.46 & 0.5234 & 0.3544 & 160.13 & \underline{3.7096} & 63.85 & 0.5238 & \jc{--} & -- & \jc{--} \\
OSEDiff~\cite{wu2024osediff} & \xmark & 1 & 18.87 & 0.4935 & 0.3669 & 150.75 & 4.0005 & 65.24 & 0.5077 & \jc{--} & -- & \jc{--} \\
PiSA-SR~\cite{sun2025pisasr} & \xmark & 1 & 20.34 & 0.5286 & 0.3707 & 164.69 & 4.1992 & 64.28 & 0.5043 & \jc{--} & -- & \jc{--} \\
\midrule
SUPIR~\cite{yu2024supir}+ReFIR~\cite{guo2024refir} & \cmark & 50 & 19.00 & 0.4711 & 0.4359 & 151.27 & 4.2745 & 62.74 & 0.4235 & \jc{0.04} & \jc{0.08} & \jc{0.02} \\
SeeSR~\cite{wu2024seesr}+ReFIR & \cmark & 50 & 20.22 & 0.5255 & 0.3452 & 137.37 & 3.7426 & \textbf{70.54} & \underline{0.5538} & \jc{\underline{0.06}} & 0.05 & \jc{\underline{0.05}} \\
\jc{iRAG~\cite{lee2025irag}} & \cmark & 50 & \jc{19.46} & \jc{0.4944} & \jc{0.4348} & \jc{176.16} & \jc{4.2657} & \jc{60.28} & \jc{0.4409} & \jc{0.01} & \jc{0.01} & \jc{0.00} \\
AdaRefSR~\cite{adarefsr2026} & \cmark & 1 & 20.48 & 0.5461 & \underline{0.2894} & \underline{127.89} & 3.8701 & 67.91 & 0.5174 & \jc{0.00} & \underline{0.21} & \jc{0.00} \\
\midrule
\rowcolor{lblueclr}\method (ours) & \cmark & 1 & \underline{20.87} & \textbf{0.5928} & \textbf{0.2082} & \textbf{84.50} & \textbf{3.3900} & \underline{69.57} & \textbf{0.5657} & \jc{\textbf{0.13}} & \textbf{0.33} & \jc{\textbf{0.17}} \\
\bottomrule
\end{tabular}
\end{table*}

\subsection{\jc{\method: one-step architecture}}
\label{sec:arch}
\noindent\textbf{Backbone and reference injection.} We use the MM-DiT of SD3.5-medium~\cite{esser2024sd3,stabilityai2024sd35} with its frozen VAE and fine-tune the transformer with LoRA~\cite{hu2022lora} (\cref{fig:arch}). MM-DiT applies joint attention over image tokens and text tokens in every block. \jc{The text stream receives a fixed empty prompt.} A separate patch embedding turns the VAE latent of the reference into tokens with the same 2D positional embedding and a learned type embedding. We append these reference tokens to the image tokens, so every block attends between image and reference tokens and learns a soft correspondence. The reference need not be aligned with the LQ input, and \method needs no ReferenceNet~\cite{hu2024animateanyone}, ControlNet~\cite{zhang2023controlnet} or explicit matching module. The null reference $\refnull$ is a single learned token that replaces every reference token.

\noindent\textbf{One-step prediction.} Let $z_y=\Enc(y\!\uparrow)$ be the latent of the LQ input upsampled to the target size, and let $\sigma_p\in(0,1]$ be a fixed noise level. Following one-step SR~\cite{wu2024osediff,zhang2024s3diff,sun2025pisasr,fang2026odtsr}, we start from the LQ latent instead of pure noise and apply the rectified-flow update once:
\begin{align}
x_p&=(1-\sigma_p)\,z_y+\sigma_p\,\epsilon,\label{eq:onestep}\\
\hat z_x&=x_p-\sigma_p\,v_\theta(x_p,t_p;y,R),\qquad \hat I=\Dec(\hat z_x),\nonumber
\end{align}
with $\epsilon\sim\calN(0,I)$ and $t_p=\sigma_p=0.43$ as in~\cite{fang2026odtsr}. The network also receives $z_y$ concatenated with $x_p$ along channels. One evaluation of the transformer and one of the decoder produce the output.

\noindent\textbf{Training objective.} \jc{At the single configuration $(x_p,t_p)$, we regress $\hat z_x$ to the clean latent $x$ with an $\ell_2$ loss, which is the velocity regression of \cref{eq:fm} with the target $(x_p-x)/\sigma_p$ in place of $\epsilon-x$.} As in one-step SR~\cite{wu2024osediff,sun2025pisasr}, we apply this reconstruction loss in pixel space and add an LPIPS term and an adversarial term (\cref{eq:total}\jc{ in \cref{sec:supp-impl}}). \jc{The scores do not enter this objective. They only decide which reference accompanies each target, so every loss term is an unweighted average over the selected pairs.}

\section{Experiments}
\label{sec:exp}

\subsection{Setup}
\label{sec:setup}
\noindent\textbf{Retrieval pool.} We build the retrieval pool from the event albums of YFCC100M~\cite{thomee2016yfcc100m}. We reconstruct albums from its Creative-Commons photos by uploader and capture time and crop sharp $512{\times}512$ targets without upscaling, which gives 10,954 training targets and a pool of 65,722 crops. Every target retrieves its $M=8$ most similar crops by DINOv2 cosine similarity~\cite{oquab2024dinov2}, excluding the crops of its own photo and taking at most one crop per photo. \jc{The pool has almost no overlap with the test sets (\cref{sec:supp-impl}).}

\noindent\textbf{Training and inference.} The second-order Real-ESRGAN pipeline~\cite{wang2021realesrgan} synthesizes real-world $\times4$ degradation online, with the degradation parameters of AdaRefSR~\cite{adarefsr2026}. Stage~1 trains for 10k iterations on these candidates, and Stage~2 for 35k iterations with hard selection. Both stages run on 8 RTX A5000 GPUs with a total batch of 16 (\cref{sec:supp-impl}). \method decodes its output latent with the tiny autoencoder TAESD3~\cite{bohan2023taesd} in place of the SD3.5 decoder for efficiency.

\noindent\textbf{Test sets and metrics.} CUFED5~\cite{zhang2019srntt} has $n=126$ images with five graded references each, and we use L1 unless stated otherwise. WR-SR~\cite{jiang2021c2matching} has $n=80$ images with web-retrieved references, and the Bird ($n=66$) and Face ($n=162$) sets come from~\cite{adarefsr2026}. We use the LQ inputs released with AdaRefSR, so our inputs are identical to theirs. We report PSNR, SSIM, LPIPS, FID, NIQE, MUSIQ and CLIPIQA~\cite{wang2004ssim,zhang2018lpips,heusel2017fid,mittal2013niqe,ke2021musiq,wang2023clipiqa} with the pyiqa protocol of AdaRefSR~\cite{chen2022pyiqa}, and the reference utility.

\subsection{\jc{Reference utility}}
\label{sec:exp-utility}
\method meets both requirements of the target utility curve (\cref{fig:collapse}). On the irrelevant side, its utility stays within ${\pm}0.03$ of zero for all seven references and all three distances, whereas AdaRefSR drops to $-0.22$ in perception. On the relevant side, the utility of \method rises monotonically with relevance, and its lead over AdaRefSR widens from a tie at L5 to $0.33$ against $0.21$ at L1. In fidelity and edges, \method gains as well where other methods are flat. With the oracle, \method reaches \jc{$0.677$} in perception and \jc{$0.61$} in fidelity and edges, against $0.27$ and near zero for AdaRefSR. Our model can thus move most of the way to the ceiling when the reference contains the answer.

\subsection{\jc{Comparison with the state-of-the-art}}
\label{sec:sota}
\begin{table}[t]
\centering
\footnotesize
\setlength{\tabcolsep}{1.5pt}%
\caption{\jc{\textbf{Comparison with AdaRefSR across references of different relevance}} on CUFED5 (real-world $\times4$, $n=126$): salt-and-pepper noise and \jc{another scene} (irrelevant), none, L1 and the ground truth. Without a reference, AdaRefSR bypasses its reference pathway (\cref{sec:supp-utility}). Better of each pair in \textbf{bold}; all 14 references in \cref{tab:refs-full}.}
\label{tab:refs}
\resizebox{\columnwidth}{!}{%
\begin{tabular}{@{}llccccccc@{}}
\toprule
Reference & Method & PSNR$\uparrow$ & SSIM$\uparrow$ & LPIPS$\downarrow$ & FID$\downarrow$ & NIQE$\downarrow$ & MUSIQ$\uparrow$ & CLIPIQA$\uparrow$ \\
\midrule
\multirow{2}{*}{S\&P noise} & AdaRefSR~\jc{\cite{adarefsr2026}} &19.77 & 0.4157 & 0.4460 & 209.09 & 3.8644 & 58.34 & \textbf{0.5106} \\
 & \cellcolor{lblueclr}\method & \cellcolor{lblueclr}\textbf{20.22} & \cellcolor{lblueclr}\textbf{0.5406} & \cellcolor{lblueclr}\textbf{0.3114} & \cellcolor{lblueclr}\textbf{126.87} & \cellcolor{lblueclr}\textbf{3.4540} & \cellcolor{lblueclr}\textbf{67.72} & \cellcolor{lblueclr}0.5093 \\
\midrule
\multirow{2}{*}{\jc{other scene}} & AdaRefSR~\jc{\cite{adarefsr2026}} &\textbf{20.47} & 0.5350 & 0.4083 & 145.80 & 3.9448 & 67.14 & 0.4928 \\
 & \cellcolor{lblueclr}\method & \cellcolor{lblueclr}20.19 & \cellcolor{lblueclr}\textbf{0.5388} & \cellcolor{lblueclr}\textbf{0.3101} & \cellcolor{lblueclr}\textbf{125.13} & \cellcolor{lblueclr}\textbf{3.4486} & \cellcolor{lblueclr}\textbf{67.98} & \cellcolor{lblueclr}\textbf{0.5113} \\
\midrule
\multirow{2}{*}{none ($\varnothing$)} & AdaRefSR~\jc{\cite{adarefsr2026}} &\textbf{20.52} & 0.5207 & 0.3770 & 166.34 & 3.7578 & 60.13 & 0.4663 \\
 & \cellcolor{lblueclr}\method & \cellcolor{lblueclr}20.26 & \cellcolor{lblueclr}\textbf{0.5412} & \cellcolor{lblueclr}\textbf{0.3110} & \cellcolor{lblueclr}\textbf{125.54} & \cellcolor{lblueclr}\textbf{3.4544} & \cellcolor{lblueclr}\textbf{67.69} & \cellcolor{lblueclr}\textbf{0.5072} \\
\midrule
\multirow{2}{*}{L1} & AdaRefSR~\jc{\cite{adarefsr2026}} &20.48 & 0.5461 & 0.2894 & 127.98 & 3.8691 & 67.91 & 0.5171 \\
 & \cellcolor{lblueclr}\method & \cellcolor{lblueclr}\textbf{20.87} & \cellcolor{lblueclr}\textbf{0.5928} & \cellcolor{lblueclr}\textbf{0.2082} & \cellcolor{lblueclr}\textbf{84.50} & \cellcolor{lblueclr}\textbf{3.3900} & \cellcolor{lblueclr}\textbf{69.57} & \cellcolor{lblueclr}\textbf{0.5657} \\
\midrule
\multirow{2}{*}{GT (oracle)} & AdaRefSR~\jc{\cite{adarefsr2026}} &20.54 & 0.5531 & 0.2673 & 114.96 & 3.8159 & 68.25 & 0.5288 \\
 & \cellcolor{lblueclr}\method & \cellcolor{lblueclr}\textbf{25.63} & \cellcolor{lblueclr}\textbf{0.8150} & \cellcolor{lblueclr}\textbf{0.0966} & \cellcolor{lblueclr}\textbf{34.87} & \cellcolor{lblueclr}\textbf{3.3462} & \cellcolor{lblueclr}\textbf{70.82} & \cellcolor{lblueclr}\textbf{0.5809} \\
\bottomrule
\end{tabular}}
\end{table}

\jc{On CUFED5 with the L1 reference, we compare \mbox{\method} with all baselines: matching-based RefSR, SISR and diffusion-based RefSR methods (\cref{tab:cufed5}). \method achieves} the best SSIM, LPIPS, FID, NIQE and CLIPIQA and the second-best PSNR and MUSIQ\jc{, and the highest utility in all three distances}. Against AdaRefSR, the strongest prior method, it lowers LPIPS from $0.289$ to $0.208$ and FID from $127.9$ to $84.5$. \jc{Only the matching-based methods reach a higher PSNR}, but their outputs are blurry, and blur lowers the pixel error at the cost of perceptual quality~\cite{blau2018perception}.

\jc{Next, we vary the relevance of the reference and compare with AdaRefSR on the same references (\cref{tab:refs}).} With an irrelevant reference, \method keeps its no-reference quality, whereas noise and images from other scenes raise the LPIPS of AdaRefSR above its no-reference values. With relevant references, \method improves with every relevance level and comes far closer to the ground truth when given it, whereas AdaRefSR changes little from L1 to the ground truth. The margin in \cref{tab:cufed5} thus comes from a stronger no-reference output, which already beats every SISR baseline in LPIPS and FID, plus a larger gain from the reference. 

On three more benchmarks (\cref{tab:more}), \method leads AdaRefSR in six of seven metrics on WR-SR, four on Bird and five on Face. It also has the best LPIPS and FID among all baselines (full table in \cref{tab:more-full}). On all three sets, the reference improves its LPIPS and FID over the null branch. Furthermore, URefSR consistently achieves higher utility than AdaRefSR on all three datasets, regardless of whether the reference is relevant or irrelevant (\cref{sec:supp-sets}).

\begin{table}[t]
\centering
\footnotesize
\setlength{\tabcolsep}{1.5pt}
\caption{\textbf{WR-SR, Bird and Face.} \method against AdaRefSR (numbers from~\cite{adarefsr2026}). \jc{Best in bold; all baselines in \cref{tab:more-full}.}}
\label{tab:more}
\resizebox{\columnwidth}{!}{%
\begin{tabular}{@{}lccccccc@{}}
\toprule
Method & PSNR$\uparrow$ & SSIM$\uparrow$ & LPIPS$\downarrow$ & FID$\downarrow$ & NIQE$\downarrow$ & MUSIQ$\uparrow$ & CLIPIQA$\uparrow$ \\
\midrule
\multicolumn{8}{@{}l}{\textit{WR-SR}~\cite{jiang2021c2matching}}\\
AdaRefSR~\cite{adarefsr2026} & 21.97 & 0.5777 & 0.3061 & 53.28 & 3.7429 & 69.86 & \textbf{0.6612} \\
\rowcolor{lblueclr}\method (ours) & \textbf{\jc{22.04}} & \textbf{\jc{0.5821}} & \textbf{\jc{0.2848}} & \textbf{\jc{41.37}} & \textbf{\jc{3.6699}} & \textbf{\jc{70.52}} & \jc{0.6502} \\
\midrule
\multicolumn{8}{@{}l}{\textit{Bird}~\cite{adarefsr2026}}\\
AdaRefSR~\cite{adarefsr2026} & \textbf{25.30} & \textbf{0.7292} & 0.2536 & 36.42 & 5.1771 & 72.00 & \textbf{0.8303} \\
\rowcolor{lblueclr}\method (ours) & \jc{25.26} & \jc{0.7273} & \textbf{\jc{0.2377}} & \textbf{\jc{36.16}} & \textbf{\jc{4.5362}} & \textbf{\jc{73.13}} & \jc{0.7784} \\
\midrule
\multicolumn{8}{@{}l}{\textit{Face}~\cite{adarefsr2026}}\\
AdaRefSR~\cite{adarefsr2026} & \textbf{27.13} & \textbf{0.7523} & 0.1749 & 42.70 & 4.4880 & 74.38 & 0.6453 \\
\rowcolor{lblueclr}\method (ours) & \textbf{27.13} & \jc{0.7482} & \textbf{\jc{0.1602}} & \textbf{\jc{36.97}} & \textbf{\jc{4.0624}} & \textbf{\jc{74.61}} & \textbf{\jc{0.6471}} \\
\bottomrule
\end{tabular}}
\end{table}

\noindent\textbf{Efficiency.} \method runs $1.4\times$ faster than AdaRefSR with half its memory and a third fewer parameters (\cref{tab:efficiency}). It appends the reference tokens to its single transformer, whereas AdaRefSR runs a ReferenceNet, a degradation estimator and an image tagger beside its SR network.

\begin{table}[t]
\centering
\footnotesize
\setlength{\tabcolsep}{3.5pt}
\caption{\textbf{Inference efficiency} for a $512{\times}512$ reference and output on one RTX A5000, batch size 1 (protocol in \cref{sec:supp-efficiency}).}
\label{tab:efficiency}
\resizebox{\columnwidth}{!}{%
\begin{tabular}{@{}lrrrr@{}}
\toprule
Method & img/s$\uparrow$ & Mem.\ (GiB)$\downarrow$ & Params & TFLOPs$\downarrow$ \\
\midrule
C$^2$-Matching~\jc{\cite{jiang2021c2matching}} & 6.92 & 2.56 & 10.5M & 2.60 \\
DATSR~\jc{\cite{cao2022datsr}} & 1.05 & 2.96 & 19.7M & 4.61 \\
SeeSR~\jc{\cite{wu2024seesr}}+ReFIR~\jc{\cite{guo2024refir}} (S50) & 0.09 & 7.64 & 2.51B & 405.0 \\
AdaRefSR~\jc{\cite{adarefsr2026}} & 2.80 & 12.00 & 3.64B & 10.58 \\
\midrule
\rowcolor{lblueclr}\method (ours) & 3.93 & 6.10 & 2.32B & 7.38 \\
\bottomrule
\end{tabular}}
\end{table}

\begin{figure*}[t]
\centering
\includegraphics[width=\textwidth]{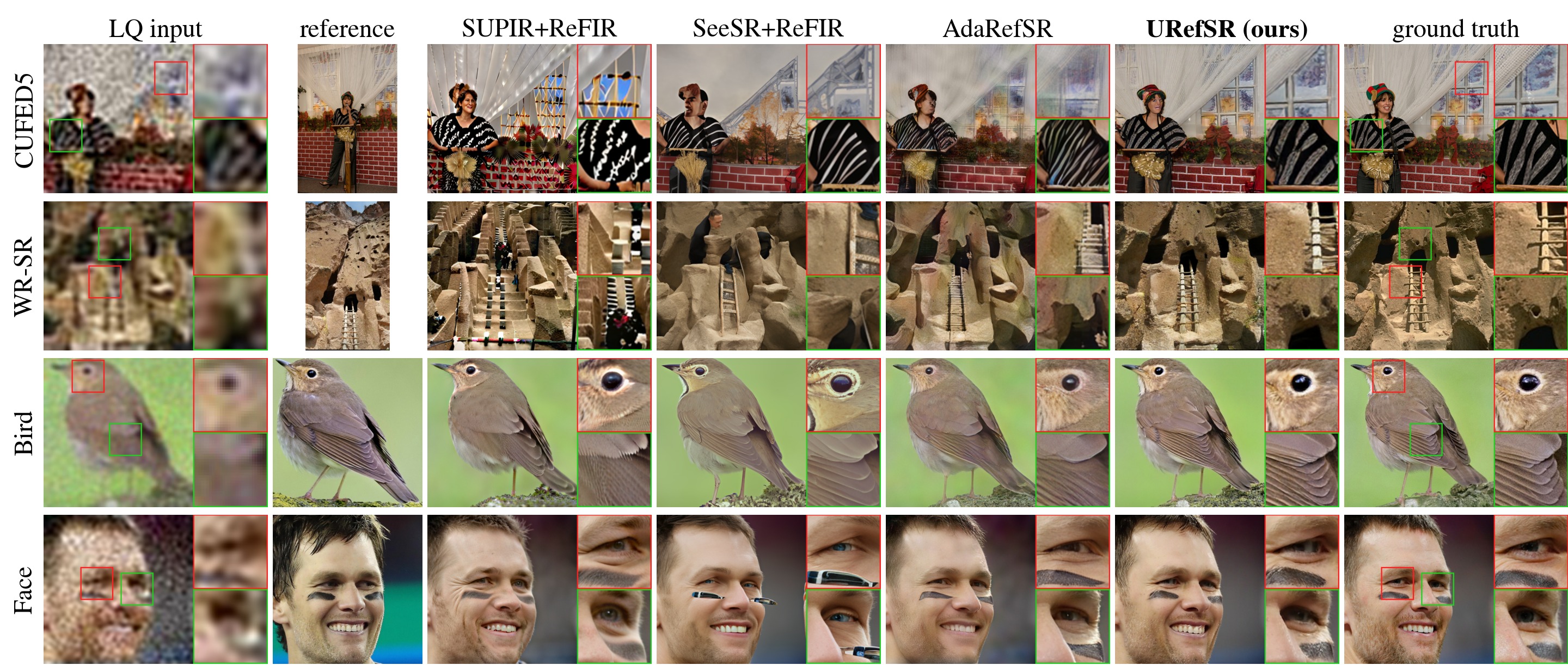}
\caption{\jc{\textbf{Qualitative comparison} with the same reference, one image per test set (real-world $\times4$). Each image shows two regions magnified on its right. The baselines fill ambiguous regions from their prior, whereas \method takes the detail from the reference.}}
\label{fig:qual-main}
\end{figure*}

\noindent\textbf{Qualitative results.} \jc{\Cref{fig:qual-main} gives every method the same reference. Where the LQ input is ambiguous, the baselines fill in content from their prior, such as a person on the cliff. \method takes this content from the reference.} When the reference shows another scene or object, \method stays near its null branch. \Cref{sec:supp-qual} shows more examples.

\subsection{Ablations}
\label{sec:ablation}
\jc{The ablations test whether \method owes its results to utility-aware training or to its backbone. Every variant therefore uses the same backbone (\cref{sec:arch}) and changes only how training uses the candidates. The first experiment keeps both stages and isolates the effect of reference selection (\cref{tab:ablation}). The second varies how Stage~2 uses the scores to choose reference images (\cref{tab:lossweights}).}

\noindent\textbf{Effect of utility-aware training.} To isolate the effect of reference selection, all three variants follow the same two-stage training schedule. Stage 1 trains with uniform reference sampling for 10k iterations. Stage 2 continues for 35k iterations using one of three strategies: \emph{Uniform sampling} randomly selects from candidates, \emph{similarity-based selection} chooses the candidate with the highest \mbox{DINOv2} similarity (top-1 retrieval), and \emph{utility-based selection}(ours) selects the candidate with the highest utility score computed by the frozen Stage-1 model. All variants share the same backbone, Stage-1 initialization, and total training iterations, differing only in Stage-2 reference selection strategy.

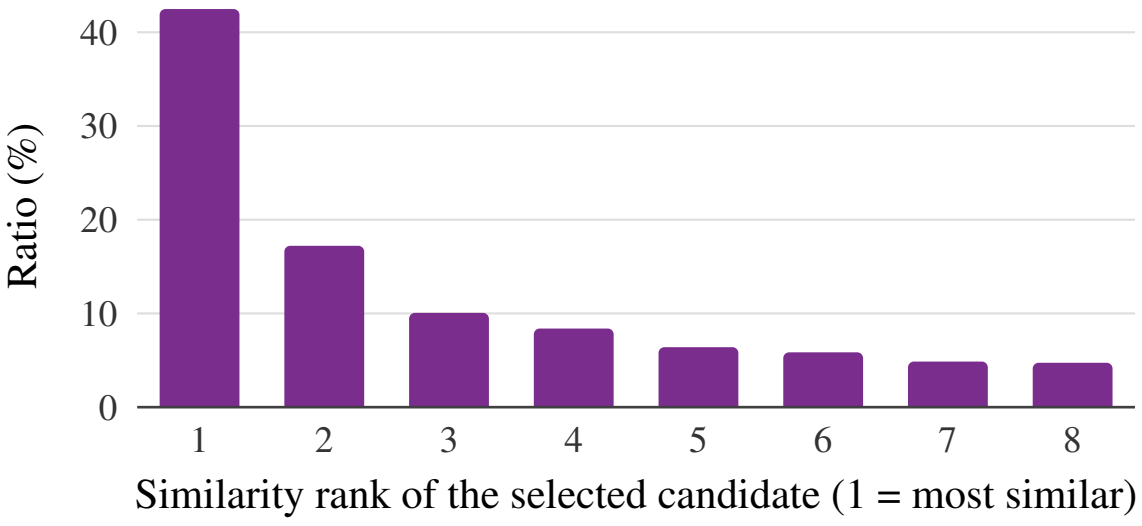
\begin{figure}[t]
\centering
\begin{tikzpicture}[x=0.825cm,y=0.062cm,font=\scriptsize,line cap=butt,line join=round]
\definecolor{barc}{HTML}{7B2D8E}%
\foreach \v in {10,20,30,40}{
  \draw[black!13,line width=0.4pt] (0,\v) -- (8,\v);
}
\foreach \v in {0,10,20,30,40}{
  \node[anchor=east,inner sep=0pt,text=black!80] at (-0.15,\v) {\v};
}
\foreach \r/\n in {1/4653,2/1886,3/1102,4/919,5/701,6/641,7/533,8/519}{
  \pgfmathsetmacro{\h}{\n/109.54}%
  \fill[barc] (\r-0.82,0) {[rounded corners=1.1pt] -- (\r-0.82,\h) -- (\r-0.18,\h)} -- (\r-0.18,0) -- cycle;
  \node[anchor=north,inner sep=0pt,text=black!80] at (\r-0.5,-2.0) {\r};
}
\draw[black!75,line width=0.5pt] (0,0) -- (8,0);
\node[anchor=north,inner sep=0pt,font=\footnotesize] at (4,-7.6) {Similarity rank of the selected candidate (1 = most similar)};
\node[rotate=90,anchor=south,inner sep=0pt,font=\footnotesize] at (-0.74,21.5) {Ratio (\%)};%
\end{tikzpicture}
\caption{\jc{\textbf{Similarity rank of the highest-scoring candidate} among the eight candidates of each training target.}}
\label{fig:score-vs-sim}
\end{figure}

With the same backbone and training schedule, utility-based selection outperforms both baselines on every metric (\cref{tab:ablation}). It achieves higher utility with relevant references while remaining robust to interference from irrelevant ones. This confirms that the improvement comes from utility-aware reference selection rather than the architecture or training schedule. Additionally, utility-based selection chooses the most similar candidate for only $42\%$ of the targets (\cref{fig:score-vs-sim}), suggesting that global similarity alone is insufficient for identifying the most useful reference.

\begin{table}[t]
\centering
\footnotesize
\setlength{\tabcolsep}{2.2pt}

\caption{\jc{\textbf{Effect of utility-aware training}} (\jc{same backbone and total iterations in every row}; CUFED5, L1 reference). $U^{\mathrm{L1}}$ \jc{and} $U^{\mathrm{GT}}$ are \jc{the} LPIPS utilities with the L1 reference \jc{and} with the oracle. \jc{The baselines are means over three training seeds (\cref{tab:seeds-train}).}}
\label{tab:ablation}
\resizebox{\columnwidth}{!}{%
\begin{tabular}{@{}lcccccc@{}}
\toprule
\jc{Training}  & \jc{PSNR$\uparrow$} & LPIPS$\downarrow$ & FID$\downarrow$ & $U^{\mathrm{L1}}\uparrow$ & $U^{\mathrm{GT}}\uparrow$ & $U^{\mathrm{irr}}\uparrow$\\
\midrule
\jc{uniform sampling}  & \jc{20.32} & \jc{0.2584} & \jc{103.5} & \jc{0.164} & \jc{0.450} & -0.105\\
\jc{similarity-based selection} & \jc{20.55} & \jc{0.2359} & \jc{94.4} & \jc{0.236} & \jc{0.620} & -0.083 \\
\rowcolor{lblueclr}\jc{utility-based selection (ours)}  & \textbf{\jc{20.87}} & \textbf{\jc{0.2082}} & \textbf{\jc{84.5}} & \textbf{\jc{0.326}} & \textbf{\jc{0.677}} & \textbf{-0.001} \\

\bottomrule
\end{tabular}}
\end{table}

\noindent\textbf{\jc{How the scores select references.}} \jc{Given the scores, different rules can choose the training references of Stage~2, and the second experiment trains one model with each of three rules (\cref{tab:lossweights}). \emph{Weighted loss} draws the reference uniformly, as Stage~1 does, and multiplies the loss of each pair by $\exp(\beta\dhat)$, clipped at a maximum. \emph{Soft sampling} draws each candidate with probability proportional to $\exp(\beta\dhat)$ and leaves the loss unweighted. \emph{Hard sampling}, its limit $\beta\to\infty$, always takes the highest-scoring candidate (\cref{alg:train}). The three models achieve comparable performance, as their sampling rules differ only in how they use the same utility scores. Among them, hard sampling consistently achieves the best results on all metrics. It is also the simplest, with no hyperparameter of its own and no clipping of heavy-tailed weights (\cref{sec:supp-lossweights}), so we use it.}

\begin{table}[t]
\centering
\footnotesize
\setlength{\tabcolsep}{2.2pt}
\caption{\jc{\textbf{Use of the scores in Stage~2}} (\jc{same backbone and scorer in every row}; CUFED5, L1 reference). \jc{Columns as in \cref{tab:ablation}. Every row is the mean over three training seeds (\cref{tab:seeds-rules}).}}
\label{tab:lossweights}
\resizebox{\columnwidth}{!}{%
\begin{tabular}{@{}lcccccc@{}}
\toprule
\jc{Use of the scores} & \jc{PSNR$\uparrow$} & LPIPS$\downarrow$ & FID$\downarrow$ & $U^{\mathrm{L1}}\uparrow$ & $U^{\mathrm{GT}}\uparrow$ & $U^{\mathrm{irr}}\uparrow$ \\
\midrule
weighted loss & \jc{20.83} & \jc{0.2089} & \jc{85.4} & \jc{0.324} & 0.675 & -0.005 \\
soft sampling & \jc{20.85} & \jc{0.2099} & \jc{86.6} & \jc{0.320} & \jc{0.674} & -0.003 \\
\rowcolor{lblueclr}hard sampling (ours) & \textbf{\jc{20.87}} & \textbf{0.2082} & \textbf{84.5} & \textbf{0.326} & \textbf{0.677} & \textbf{-0.001}\\
\bottomrule
\end{tabular}}
\end{table}

\section{Conclusion \& Limitations}
\label{sec:conclusion}
We studied whether RefSR models effectively use their references. We proposed the reference utility metric and revealed reference collapse in existing methods. To address this issue, we proposed an EM-inspired two-stage training strategy: a frozen first-stage model ranks candidate references by their loss gaps, and a second stage trains on the highest-scoring candidate for each target. Across four benchmarks, URefSR benefits from relevant references while remaining robust to irrelevant ones.

\noindent\textbf{Limitations.} Our evaluation primarily relies on synthetic degradations. The reliability of URefSR on naturally degraded photographs, particularly under degradations outside the training distribution, requires further validation.

{
    \small
    \bibliographystyle{ieeenat_fullname}
    \bibliography{main}
}

\clearpage
\setcounter{page}{1}
\renewcommand{\thepage}{S\arabic{page}}
\maketitlesupplementary
\appendix

\section{\jc{Utility-aware training: further analysis}}
\label{sec:supp-analysis}

\subsection{\jc{Realizations of selection}}
\label{sec:supp-lossweights}
All three realizations of \cref{tab:lossweights} start from the same scores. The frozen Stage-1 scorer gives every pair $(x,R_m)$ the loss gap $\rawd$ of \cref{eq:draw}, and the calibrated score $\dhat$ divides it by the 95th percentile $s$ of the gaps (\cref{sec:supp-scorer}). They differ only in how the scores enter training.

\paragraph{Weighted loss.} Every pair is a training item, so the reference of a target is drawn uniformly from its candidates. The generator loss of the pair is multiplied by $w=\min\{\exp(\beta\dhat),w_{\max}\}$ with $\beta=2$ and $w_{\max}=10$. The weight multiplies the per-sample reconstruction terms and the adversarial term, whereas the discriminator loss and the pairs with a dropped reference keep weight one. Within a target \jc{and before clipping}, $w$ is proportional to the sampling probability $\pi_m$ of \cref{eq:weight} \jc{at the same $\beta$}, and weighting a uniformly drawn candidate by $M\pi_m$ has the same expected loss as drawing it with probability $\pi_m$. The weights are heavy-tailed: unclipped, their effective sample size at $\beta=2$ is $3\%$ of the data, and $w_{\max}$ clips $3\%$ of them and flattens the tilt.

\paragraph{Soft sampling.} Every target is a training item whose reference is drawn with probability $\pi_m\propto\exp(\beta\dhat_m)$ over its candidates (\cref{eq:weight}), with $\beta=6$, and the loss is unweighted. \jc{The drawn reference is dropped} with probability $p_\refnull$, as in Stage~2. No clipping is needed, and every loss term, the adversarial one included, sees the selected pairs.

\paragraph{Hard sampling.} Hard sampling is the limit $\beta\to\infty$ of soft sampling: every target trains with its highest-scoring candidate, $m^\star=\argmax_m\rawd$, which needs neither $s$ nor $\beta$ (\cref{alg:train}). \jc{The null replacement stays} as in soft sampling.

\subsection{\jc{The scorer}}
\label{sec:supp-scorer}
For a multi-step scorer, $\ell^{c}_k=\|v_\phi(x_{t_k},t_k;y,c)-(\epsilon_k-x)\|_2^2$ is the loss of \cref{eq:fm} at $x_{t_k}=(1-t_k)x+t_k\epsilon_k$ on a small grid $\{t_k\}$ that discretizes the bound. Our scorer is one-step, so its denoising loss is defined only at its operating point. With $x_{p,k}=(1-\sigma_p)z_y+\sigma_p\epsilon_k$ (\cref{eq:onestep}), the loss of branch $c$ is
\begin{equation}
\ell^{c}_k=\big\|x_{p,k}-\sigma_p\,v_\phi(x_{p,k},t_p;y,c)-x\big\|_2^2 ,
\label{eq:lk}
\end{equation}
It equals $\sigma_p^2$ times a velocity regression loss at $(x_{p,k},t_p)$ with target $(x_{p,k}-x)/\sigma_p$\jc{, which is $(\epsilon_k-x)+\tfrac{1-\sigma_p}{\sigma_p}(z_y-x)$ and reduces to the target of \cref{eq:fm} when $z_y=x$. This loss is the one-step counterpart of \cref{eq:fm}} at the single configuration at which the model is trained and used. We evaluate the null branch once per target, because it does not depend on $R$.

\paragraph{Calibration.}
\jc{For the soft variants of \cref{sec:ablation}, we put the gaps on a common scale: the \emph{score} $\dhat=\rawd/s$ divides the gap by the 95th percentile $s$ of the gaps.} The soft variants draw $R_m$ with probability
\begin{equation}
\pi_m=\frac{\exp(\beta\,\dhat_m)}{\sum_{j=1}^{M}\exp(\beta\,\dhat_j)} ,
\label{eq:weight}
\end{equation}
where $\beta$ absorbs the scale $s$. Hard selection is the limit $\beta\to\infty$ and needs no calibration.

The data support this ordering. \jc{Hard selection raises utility (\cref{tab:ablation}).}

\paragraph{\jc{Scorer and retrieval similarity.}}\label{sec:supp-nolabels}
\jc{The scorer ranks candidates better than the retrieval similarity. In the retrieval pool, the eight candidates of a target mix crops from its album with look-alikes from other albums. The scores separate the two with an AUC of $0.89$, against $0.76$ for the DINOv2 similarity. The top-1 candidate of the scorer comes from the target's album for $78\%$ of the targets, against $73\%$ for top-1 retrieval and $51\%$ for uniform sampling.}

\subsection{\jc{Our model needs no guidance}}
\label{sec:why}
\begin{figure}[t]
\centering
\includegraphics[width=0.55\columnwidth]{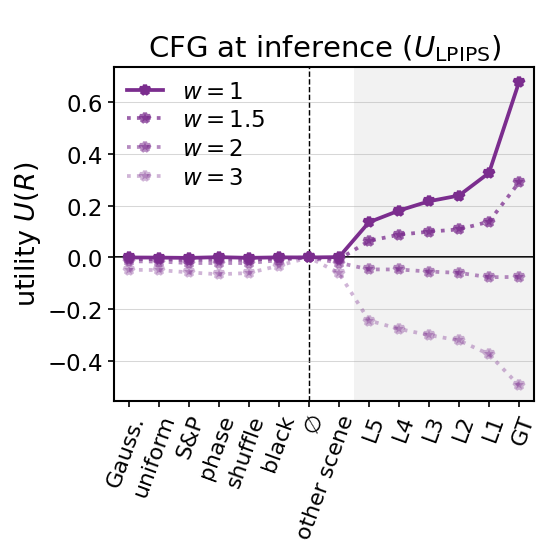}
\caption{\textbf{Classifier-free guidance on \method.} Perceptual utility along the reference sweep of \cref{fig:collapse} for \jc{the model of \cref{tab:cufed5}} with guidance scale $w$ at inference; $w=1$ is the model as used. Guidance lowers the utility of every reference, the irrelevant ones included.}
\label{fig:cfg}
\end{figure}

\method runs without classifier-free guidance, and guidance at inference would hurt it (\cref{fig:cfg}). \jc{With $w=2$ on the model of \cref{tab:cufed5}, the utility is negative for the L1 reference ($-0.076$), for the oracle ($-0.075$) and on average over the irrelevant references ($-0.018$), and LPIPS rises from $0.208$ to $0.330$. Already at $w=1.5$, the utility of the L1 reference falls from $0.33$ to $0.14$. For a one-step predictor, the extrapolated prediction overshoots. Guidance therefore makes irrelevant references harmful and lowers the help of relevant ones, whereas selection raises this help.}

\paragraph{\jc{Relation to \cref{fig:teaser}(b).}} \jc{\Cref{fig:teaser}(b) and \cref{fig:cfg} make different statements. The schematic of \cref{fig:teaser}(b) illustrates how guidance acts on a model that suffers from reference collapse: a global factor scales every reaction of the model to its reference, the harmful ones together with the helpful ones (\cref{prop:tilt}). It is an illustration of this mechanism, not a measurement. \Cref{fig:cfg} asks a different question: whether \method, once trained with utility-aware selection, still gains from guidance. It does not. Its single prediction already uses the reference, the extrapolation of guidance overshoots, and every utility falls. The experiment therefore shows that our model needs no guidance; it is not a test of guidance on other RefSR models.}

\subsection{\jc{Additional theory}}
\label{sec:supp-theory}
\paragraph{Loss gap as a log-ratio estimate.}
For a flow model with condition $c$, a time-weighted integral of the loss of \cref{eq:fm} bounds the negative log-likelihood:
\begin{equation}
-\log p_c(x)\;\le\;\tfrac12\int_0^1 \lambda(t)\,\E_{\epsilon}\big\|v_\phi(x_t,t;y,c)-(\epsilon-x)\big\|_2^2\,\mathrm dt\;+\;C.
\end{equation}
Here $\lambda$ is the weighting of~\cite{kingma2023elbo}, and the constant $C$ does not depend on $c$~\cite{kingma2021vdm,song2021mle,lipman2024guide}. For the two branches $c\in\{R,\refnull\}$ of one model, $C$ cancels. The difference of the two bounds therefore equals $\log p_R(x)-\log p_\refnull(x)=\log r(x,R;y)$, up to the difference of the two bound slacks. 

Our scorer is one-step, so the loss gap is not an unbiased estimate of $\log r$. \cref{eq:lk} evaluates the integrand at the single configuration $(x_p,t_p)$. Moreover, $x_p$ is built from the LQ latent $z_y$ instead of from $x$. \cref{eq:lk} is therefore one point of the integrand under a shifted input distribution \jc{and a shifted target}. \jc{Hard selection uses only the order of a target's references, which an offset and a scale do not change.} 

\paragraph{Why training-time selection, not guidance.}
CFG with scale $w$ extrapolates toward $p_1\,r^{\,w-1}$ (\cref{prop:tilt}), but it realizes this tilt differently from selection. CFG extrapolates the two branches of a model that suffers from collapse. The reaction of this model to $R$ contains a spurious component. CFG scales this reaction by a global $w$, whether $R$ is informative or not. The extrapolation is exact only for the marginal at $t=0$, not for a one-step predictor. Even with exact branches, guided sampling does not draw from the tilted distribution~\cite{chidambaram2024guidance,bradley2025cfgpc}.

Our training instead changes the data that the model fits. Selection depends on the data through an estimate of the \jc{pointwise mutual information $\log r$}, not on the reaction of the final model at inference. Hard selection pairs every target with its most informative candidate. The learned model is a plain conditional model, evaluated once, whereas guidance doubles the network evaluations. \jc{With $w=2$, the model of \cref{tab:cufed5} reaches LPIPS $0.330$ with utility $-0.076$ at L1, $-0.075$ at the oracle and $-0.018$ for irrelevant references (\cref{sec:why}).}

\paragraph{Guidance and the tilted conditional.}
The following proposition identifies the distribution toward which guidance extrapolates (\cref{sec:intro}).
\begin{proposition}[Tilted conditional]
\label{prop:tilt}
\jc{Let $p_1=p(\cdot\mid y,R)$ and $p_0=p(\cdot\mid y)$, so that $r=p_1/p_0$.} For $\beta\ge 0$ and $Z_\beta(y,R)=\E_{x\sim p_1}[r(x,R;y)^\beta]<\infty$, the unique maximizer of $\beta\,\E_{x\sim q}[\log r(x,R;y)]-\KL(q\,\|\,p_1)$ over densities $q$ is
\begin{equation}
q^\star_\beta(x\mid y,R)=\frac{p_1(x)\,r(x,R;y)^{\beta}}{Z_\beta(y,R)}\;\propto\;p_1(x)^{1+\beta}\,p_0(x)^{-\beta} .
\label{eq:qstar}
\end{equation}
\end{proposition}
CFG with scale $w$ follows the score of $p_1^{\,w}p_0^{\,1-w}$, so it targets $q^\star_\beta$ with $\beta=w-1$.

\paragraph{Proof of \cref{prop:tilt}.}
For any density $q$,
\begin{align}
&\phantom{=}\;\beta\,\E_{q}[\log r]-\KL(q\,\|\,p_1)\nonumber\\
&=\int q(x)\Big[\log r(x,R;y)^{\beta}-\log\frac{q(x)}{p_1(x)}\Big]\mathrm dx\\
&=\int q(x)\log\frac{p_1(x)\,r(x,R;y)^{\beta}}{q(x)}\,\mathrm dx\\
&=\int q(x)\log\frac{q^\star_\beta(x)\,Z_\beta(y,R)}{q(x)}\,\mathrm dx\\
&=-\KL(q\,\|\,q^\star_\beta)+\log Z_\beta(y,R).
\end{align}
Since $\KL(q\,\|\,q^\star_\beta)\ge0$ with equality iff $q=q^\star_\beta$ almost everywhere, $q^\star_\beta$ is the unique maximizer. \qed

\section{\jc{Additional results}}
\label{sec:supp-results}

\subsection{\jc{Quality across references}}
\label{sec:supp-refs}
\Cref{tab:refs-full} extends \cref{tab:refs} to all 14 references of the sweep. \method returns its no-reference quality for all seven irrelevant references, and its PSNR, SSIM, LPIPS and FID improve monotonically from L5 to L1 and the ground truth. AdaRefSR loses quality under the noise and scrambled references and gains little along the relevance levels.

\begin{table}[t]
\centering
\footnotesize
\setlength{\tabcolsep}{1.5pt}%
\caption{\textbf{Both models with every reference of the sweep} on CUFED5 (real-world $\times4$, $n=126$), from the seven irrelevant references over none to L5--L1 and the ground truth. Without a reference, AdaRefSR bypasses its reference pathway (\cref{sec:supp-utility}). Better of each pair in \textbf{bold}.}
\label{tab:refs-full}
\resizebox{\columnwidth}{!}{%
\begin{tabular}{@{}llccccccc@{}}
\toprule
Reference & Method & PSNR$\uparrow$ & SSIM$\uparrow$ & LPIPS$\downarrow$ & FID$\downarrow$ & NIQE$\downarrow$ & MUSIQ$\uparrow$ & CLIPIQA$\uparrow$ \\
\midrule
\multirow{2}{*}{Gaussian noise} & AdaRefSR~\jc{\cite{adarefsr2026}} &\textbf{20.36} & 0.4699 & 0.4195 & 179.55 & 3.9178 & 58.40 & 0.4661 \\
 & \cellcolor{lblueclr}\method & \cellcolor{lblueclr}20.29 & \cellcolor{lblueclr}\textbf{0.5415} & \cellcolor{lblueclr}\textbf{0.3111} & \cellcolor{lblueclr}\textbf{126.75} & \cellcolor{lblueclr}\textbf{3.4358} & \cellcolor{lblueclr}\textbf{67.47} & \cellcolor{lblueclr}\textbf{0.5060} \\
\midrule
\multirow{2}{*}{uniform noise} & AdaRefSR~\jc{\cite{adarefsr2026}} &20.18 & 0.4465 & 0.4468 & 189.81 & 4.1226 & 56.70 & 0.4525 \\
 & \cellcolor{lblueclr}\method & \cellcolor{lblueclr}\textbf{20.31} & \cellcolor{lblueclr}\textbf{0.5419} & \cellcolor{lblueclr}\textbf{0.3111} & \cellcolor{lblueclr}\textbf{126.81} & \cellcolor{lblueclr}\textbf{3.4472} & \cellcolor{lblueclr}\textbf{67.42} & \cellcolor{lblueclr}\textbf{0.5069} \\
\midrule
\multirow{2}{*}{S\&P noise} & AdaRefSR~\jc{\cite{adarefsr2026}} &19.77 & 0.4157 & 0.4460 & 209.09 & 3.8644 & 58.34 & \textbf{0.5106} \\
 & \cellcolor{lblueclr}\method & \cellcolor{lblueclr}\textbf{20.22} & \cellcolor{lblueclr}\textbf{0.5406} & \cellcolor{lblueclr}\textbf{0.3114} & \cellcolor{lblueclr}\textbf{126.87} & \cellcolor{lblueclr}\textbf{3.4540} & \cellcolor{lblueclr}\textbf{67.72} & \cellcolor{lblueclr}0.5093 \\
\midrule
\multirow{2}{*}{phase-scrambled GT} & AdaRefSR~\jc{\cite{adarefsr2026}} &\textbf{20.35} & 0.5158 & 0.3817 & 175.38 & 3.9682 & 56.59 & 0.3832 \\
 & \cellcolor{lblueclr}\method & \cellcolor{lblueclr}20.21 & \cellcolor{lblueclr}\textbf{0.5391} & \cellcolor{lblueclr}\textbf{0.3110} & \cellcolor{lblueclr}\textbf{126.71} & \cellcolor{lblueclr}\textbf{3.4430} & \cellcolor{lblueclr}\textbf{67.45} & \cellcolor{lblueclr}\textbf{0.5114} \\
\midrule
\multirow{2}{*}{shuffled GT} & AdaRefSR~\jc{\cite{adarefsr2026}} &20.04 & 0.4352 & 0.4322 & 192.23 & 3.7339 & 58.53 & \textbf{0.5147} \\
 & \cellcolor{lblueclr}\method & \cellcolor{lblueclr}\textbf{20.24} & \cellcolor{lblueclr}\textbf{0.5408} & \cellcolor{lblueclr}\textbf{0.3112} & \cellcolor{lblueclr}\textbf{126.06} & \cellcolor{lblueclr}\textbf{3.4469} & \cellcolor{lblueclr}\textbf{67.61} & \cellcolor{lblueclr}0.5053 \\
\midrule
\multirow{2}{*}{black image} & AdaRefSR~\jc{\cite{adarefsr2026}} &\textbf{20.54} & \textbf{0.5464} & 0.3897 & 154.88 & 4.3250 & 66.53 & 0.4833 \\
 & \cellcolor{lblueclr}\method & \cellcolor{lblueclr}20.23 & \cellcolor{lblueclr}0.5404 & \cellcolor{lblueclr}\textbf{0.3107} & \cellcolor{lblueclr}\textbf{126.73} & \cellcolor{lblueclr}\textbf{3.4640} & \cellcolor{lblueclr}\textbf{67.76} & \cellcolor{lblueclr}\textbf{0.5048} \\
\midrule
\multirow{2}{*}{\jc{other scene}} & AdaRefSR~\jc{\cite{adarefsr2026}} &\textbf{20.47} & 0.5350 & 0.4083 & 145.80 & 3.9448 & 67.14 & 0.4928 \\
 & \cellcolor{lblueclr}\method & \cellcolor{lblueclr}20.19 & \cellcolor{lblueclr}\textbf{0.5388} & \cellcolor{lblueclr}\textbf{0.3101} & \cellcolor{lblueclr}\textbf{125.13} & \cellcolor{lblueclr}\textbf{3.4486} & \cellcolor{lblueclr}\textbf{67.98} & \cellcolor{lblueclr}\textbf{0.5113} \\
\midrule
\multirow{2}{*}{none ($\varnothing$)} & AdaRefSR~\jc{\cite{adarefsr2026}} &\textbf{20.52} & 0.5207 & 0.3770 & 166.34 & 3.7578 & 60.13 & 0.4663 \\
 & \cellcolor{lblueclr}\method & \cellcolor{lblueclr}20.26 & \cellcolor{lblueclr}\textbf{0.5412} & \cellcolor{lblueclr}\textbf{0.3110} & \cellcolor{lblueclr}\textbf{125.54} & \cellcolor{lblueclr}\textbf{3.4544} & \cellcolor{lblueclr}\textbf{67.69} & \cellcolor{lblueclr}\textbf{0.5072} \\
\midrule
\multirow{2}{*}{L5} & AdaRefSR~\jc{\cite{adarefsr2026}} &\textbf{20.48} & 0.5395 & 0.3166 & 134.21 & 3.9407 & 67.25 & 0.5039 \\
 & \cellcolor{lblueclr}\method & \cellcolor{lblueclr}20.32 & \cellcolor{lblueclr}\textbf{0.5497} & \cellcolor{lblueclr}\textbf{0.2683} & \cellcolor{lblueclr}\textbf{107.44} & \cellcolor{lblueclr}\textbf{3.4319} & \cellcolor{lblueclr}\textbf{68.75} & \cellcolor{lblueclr}\textbf{0.5474} \\
\midrule
\multirow{2}{*}{L4} & AdaRefSR~\jc{\cite{adarefsr2026}} &\textbf{20.48} & 0.5414 & 0.3098 & 131.48 & 3.9357 & 67.58 & 0.5096 \\
 & \cellcolor{lblueclr}\method & \cellcolor{lblueclr}20.34 & \cellcolor{lblueclr}\textbf{0.5564} & \cellcolor{lblueclr}\textbf{0.2535} & \cellcolor{lblueclr}\textbf{103.15} & \cellcolor{lblueclr}\textbf{3.4126} & \cellcolor{lblueclr}\textbf{68.96} & \cellcolor{lblueclr}\textbf{0.5506} \\
\midrule
\multirow{2}{*}{L3} & AdaRefSR~\jc{\cite{adarefsr2026}} &\textbf{20.45} & 0.5422 & 0.3048 & 128.71 & 3.8958 & 67.62 & 0.5020 \\
 & \cellcolor{lblueclr}\method & \cellcolor{lblueclr}\textbf{20.45} & \cellcolor{lblueclr}\textbf{0.5637} & \cellcolor{lblueclr}\textbf{0.2420} & \cellcolor{lblueclr}\textbf{99.53} & \cellcolor{lblueclr}\textbf{3.4186} & \cellcolor{lblueclr}\textbf{69.04} & \cellcolor{lblueclr}\textbf{0.5484} \\
\midrule
\multirow{2}{*}{L2} & AdaRefSR~\jc{\cite{adarefsr2026}} &20.45 & 0.5415 & 0.3013 & 129.23 & 3.8594 & 67.99 & 0.5055 \\
 & \cellcolor{lblueclr}\method & \cellcolor{lblueclr}\textbf{20.49} & \cellcolor{lblueclr}\textbf{0.5676} & \cellcolor{lblueclr}\textbf{0.2350} & \cellcolor{lblueclr}\textbf{95.17} & \cellcolor{lblueclr}\textbf{3.3849} & \cellcolor{lblueclr}\textbf{69.34} & \cellcolor{lblueclr}\textbf{0.5496} \\
\midrule
\multirow{2}{*}{L1} & AdaRefSR~\jc{\cite{adarefsr2026}} &20.48 & 0.5461 & 0.2894 & 127.98 & 3.8691 & 67.91 & 0.5171 \\
 & \cellcolor{lblueclr}\method & \cellcolor{lblueclr}\textbf{20.87} & \cellcolor{lblueclr}\textbf{0.5928} & \cellcolor{lblueclr}\textbf{\jc{0.2082}} & \cellcolor{lblueclr}\textbf{\jc{84.50}} & \cellcolor{lblueclr}\textbf{\jc{3.3900}} & \cellcolor{lblueclr}\textbf{\jc{69.57}} & \cellcolor{lblueclr}\textbf{\jc{0.5657}} \\
\midrule
\multirow{2}{*}{GT (oracle)} & AdaRefSR~\jc{\cite{adarefsr2026}} &20.54 & 0.5531 & 0.2673 & 114.96 & 3.8159 & 68.25 & 0.5288 \\
 & \cellcolor{lblueclr}\method & \cellcolor{lblueclr}\textbf{25.63} & \cellcolor{lblueclr}\textbf{0.8150} & \cellcolor{lblueclr}\textbf{0.0966} & \cellcolor{lblueclr}\textbf{34.87} & \cellcolor{lblueclr}\textbf{3.3462} & \cellcolor{lblueclr}\textbf{70.82} & \cellcolor{lblueclr}\textbf{0.5809} \\
\bottomrule
\end{tabular}}
\end{table}

\subsection{Efficiency}
\label{sec:supp-efficiency}
\begin{figure}[t]
\centering
\includegraphics[width=\columnwidth]{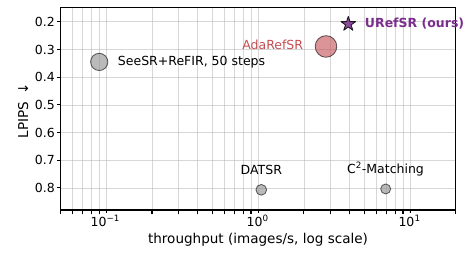}
\caption{\textbf{Quality--efficiency trade-off} on CUFED5 (L1 reference): LPIPS against throughput (log scale). Marker area shows peak memory (\cref{tab:efficiency}). \method has the lowest LPIPS, runs faster than AdaRefSR and needs half its memory.}
\label{fig:tradeoff}
\end{figure}

\Cref{tab:efficiency,fig:tradeoff} compare the inference cost. With one transformer evaluation and no auxiliary reference network, \method runs at 3.9 images/s, against 2.8 for AdaRefSR. It needs 6.1 instead of 12.0\,GiB of memory and a third fewer parameters, and it is ${\sim}40\times$ faster than the 50-step SeeSR+ReFIR pipeline. \jc{C$^2$-Matching is faster, but the FID of both matching-based networks is more than three times higher} (\cref{tab:cufed5}). For \method, throughput is the median of 30 timed runs after warm-up (bf16, eager mode) and covers VAE encoding of the LQ input and the reference, one transformer evaluation and TAESD3 decoding (\cref{sec:setup}). Parameters include the VAE encoder and the TAESD3 decoder, and FLOPs cover the whole call. The AdaRefSR timing (fp16, 20 runs) includes its degradation estimator, two RAM taggings, ReferenceNet and SR U-Net.

\subsection{Results on WR-SR, Bird and Face}
\label{sec:supp-sets}
\begin{table*}[t]
\centering
\footnotesize
\setlength{\tabcolsep}{6.5pt}
\caption{\jc{\textbf{Comparison with all baselines on WR-SR, Bird and Face} (real-world $\times4$). The numbers of the baselines are those that AdaRefSR~\cite{adarefsr2026} reports on the same LQ inputs (\cref{sec:supp-impl}); \cref{tab:more} shows the last two rows of each test set. Best of each test set in \textbf{bold}, second best \underline{underlined}.}}
\label{tab:more-full}
\jc{\unskip
\begin{tabular}{@{}lccccccccc@{}}
\toprule
Method & Ref & Steps & PSNR$\uparrow$ & SSIM$\uparrow$ & LPIPS$\downarrow$ & FID$\downarrow$ & NIQE$\downarrow$ & MUSIQ$\uparrow$ & CLIPIQA$\uparrow$ \\
\midrule
\multicolumn{10}{@{}l}{\textit{WR-SR}~\cite{jiang2021c2matching}}\\
C$^2$-Matching~\cite{jiang2021c2matching} & \cmark & 1 & \underline{22.88} & 0.5784 & 0.7471 & 153.16 & 9.0121 & 19.98 & 0.1527 \\
DATSR~\cite{cao2022datsr} & \cmark & 1 & \textbf{22.90} & 0.5820 & 0.7583 & 153.53 & 9.3999 & 20.11 & 0.1613 \\
Real-ESRGAN~\cite{wang2021realesrgan} & \xmark & 1 & 22.15 & \textbf{0.5974} & 0.3631 & 97.91 & 3.6976 & 64.52 & 0.6076 \\
S3Diff~\cite{zhang2024s3diff} & \xmark & 1 & 21.91 & 0.5620 & 0.3542 & 63.82 & 4.4171 & 63.82 & 0.6149 \\
OSEDiff~\cite{wu2024osediff} & \xmark & 1 & 21.33 & 0.5603 & 0.3261 & 71.51 & 3.7364 & \underline{71.19} & \underline{0.6899} \\
PiSA-SR~\cite{sun2025pisasr} & \xmark & 1 & 21.88 & 0.5682 & 0.3383 & 63.00 & 4.0359 & 69.52 & 0.6407 \\
SUPIR~\cite{yu2024supir}+ReFIR~\cite{guo2024refir} & \cmark & 50 & 21.01 & 0.5378 & 0.3949 & 76.50 & \textbf{3.6407} & 70.12 & 0.6219 \\
SeeSR~\cite{wu2024seesr}+ReFIR & \cmark & 50 & 21.83 & 0.5673 & 0.3435 & 61.96 & 3.8919 & \textbf{72.15} & \textbf{0.7120} \\
AdaRefSR~\cite{adarefsr2026} & \cmark & 1 & 21.97 & 0.5777 & \underline{0.3061} & \underline{53.28} & 3.7429 & 69.86 & 0.6612 \\
\rowcolor{lblueclr}\method (ours) & \cmark & 1 & 22.04 & \underline{0.5821} & \textbf{0.2848} & \textbf{41.37} & \underline{3.6699} & 70.52 & 0.6502 \\
\midrule
\multicolumn{10}{@{}l}{\textit{Bird}~\cite{adarefsr2026}}\\
Real-ESRGAN~\cite{wang2021realesrgan} & \xmark & 1 & 25.08 & 0.7044 & 0.5306 & 178.88 & 8.8496 & 29.31 & 0.3571 \\
S3Diff~\cite{zhang2024s3diff} & \xmark & 1 & 24.84 & 0.7106 & 0.2903 & 60.95 & 5.3195 & 73.11 & 0.8285 \\
OSEDiff~\cite{wu2024osediff} & \xmark & 1 & 23.79 & 0.7086 & 0.2949 & 49.19 & 4.9796 & \underline{74.76} & \underline{0.8451} \\
PiSA-SR~\cite{sun2025pisasr} & \xmark & 1 & 24.49 & 0.7003 & 0.2816 & 68.00 & \underline{4.8513} & 74.36 & 0.8373 \\
SUPIR~\cite{yu2024supir}+ReFIR~\cite{guo2024refir} & \cmark & 50 & 23.83 & 0.6974 & 0.3811 & 94.93 & 5.4422 & 63.67 & 0.6478 \\
SeeSR~\cite{wu2024seesr}+ReFIR & \cmark & 50 & 23.72 & 0.6985 & 0.2945 & 52.40 & 5.6182 & \textbf{75.11} & \textbf{0.8617} \\
AdaRefSR~\cite{adarefsr2026} & \cmark & 1 & \textbf{25.30} & \textbf{0.7292} & \underline{0.2536} & \underline{36.42} & 5.1771 & 72.00 & 0.8303 \\
\rowcolor{lblueclr}\method (ours) & \cmark & 1 & \underline{25.26} & \underline{0.7273} & \textbf{0.2377} & \textbf{36.16} & \textbf{4.5362} & 73.13 & 0.7784 \\
\midrule
\multicolumn{10}{@{}l}{\textit{Face}~\cite{adarefsr2026}}\\
CodeFormer~\cite{zhou2022codeformer} & \xmark & 1 & 26.27 & 0.7082 & 0.3798 & 99.66 & 5.4105 & 63.99 & 0.5192 \\
DMDNet~\cite{li2023dmdnet} & \cmark & 1 & 26.90 & 0.7472 & 0.2316 & 56.63 & 4.6030 & 72.95 & 0.6395 \\
Real-ESRGAN~\cite{wang2021realesrgan} & \xmark & 1 & 26.17 & 0.7142 & 0.5113 & 162.43 & 8.9504 & 26.48 & 0.3630 \\
S3Diff~\cite{zhang2024s3diff} & \xmark & 1 & 26.69 & 0.7344 & 0.2189 & 51.12 & 5.0599 & 74.11 & 0.6963 \\
OSEDiff~\cite{wu2024osediff} & \xmark & 1 & 25.53 & 0.7434 & 0.2263 & 55.04 & 4.9550 & 71.77 & 0.6459 \\
PiSA-SR~\cite{sun2025pisasr} & \xmark & 1 & 26.24 & 0.7254 & 0.2126 & 48.92 & 4.5423 & \textbf{75.99} & \underline{0.7191} \\
SUPIR~\cite{yu2024supir}+ReFIR~\cite{guo2024refir} & \cmark & 50 & 25.72 & 0.7062 & 0.2623 & 57.14 & \textbf{3.9686} & 73.09 & 0.6260 \\
SeeSR~\cite{wu2024seesr}+ReFIR & \cmark & 50 & 26.32 & 0.7375 & 0.2293 & 57.29 & 5.2885 & \underline{75.42} & \textbf{0.7236} \\
FaceMe~\cite{liu2025faceme} & \cmark & 50 & 26.66 & 0.7245 & 0.2500 & 54.33 & 4.7295 & 72.41 & 0.6483 \\
InstantRestore~\cite{zhang2024instantrestore} & \cmark & 1 & 26.22 & 0.7350 & 0.2070 & 51.23 & 5.9473 & 69.72 & 0.5726 \\
AdaRefSR~\cite{adarefsr2026} & \cmark & 1 & \textbf{27.13} & \textbf{0.7523} & \underline{0.1749} & \underline{42.70} & 4.4880 & 74.38 & 0.6453 \\
\rowcolor{lblueclr}\method (ours) & \cmark & 1 & \textbf{27.13} & \underline{0.7482} & \textbf{0.1602} & \textbf{36.97} & \underline{4.0624} & 74.61 & 0.6471 \\
\bottomrule
\end{tabular}}
\end{table*}
\begin{figure}[t]
\centering
\includegraphics[width=\columnwidth]{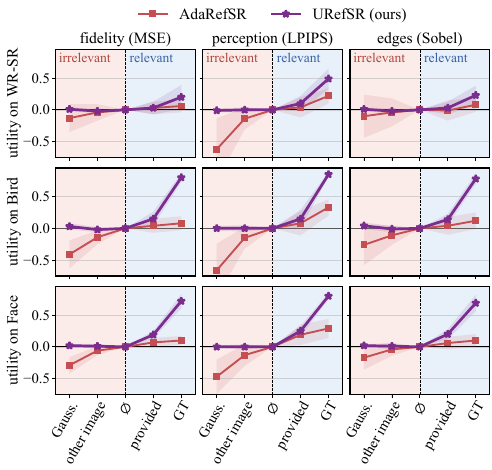}
\caption{\jc{\textbf{Reference utility of AdaRefSR and \method on WR-SR, Bird and Face}, drawn as the curves of \cref{fig:collapse}; shading is $\pm1$ std over the images. Noise degrades AdaRefSR on every set. \method stays near zero for irrelevant references and gains the most from the ground truth.}}
\label{fig:utility-sets}
\end{figure}
\Cref{tab:more} compares \method with AdaRefSR on the three sets. \method leads on every metric on WR-SR except CLIPIQA, and on LPIPS, FID, NIQE and MUSIQ on Bird and Face\jc{, with CLIPIQA as well on Face}. AdaRefSR keeps the best PSNR and SSIM on Bird and Face and the best CLIPIQA on WR-SR and Bird.

\jc{\Cref{tab:more-full} adds the other baselines that AdaRefSR compares with on these sets. Among all methods, \method has the best LPIPS and FID on all three sets and the best NIQE on Bird, and it is best or second best in 14 of the 21 columns. On WR-SR, the matching-based methods lead in PSNR and Real-ESRGAN in SSIM. SeeSR+ReFIR, OSEDiff and PiSA-SR lead in MUSIQ and CLIPIQA on all three sets, where \method ranks third or fourth in MUSIQ and fourth to sixth in CLIPIQA.}

\jc{\Cref{fig:utility-sets} shows the reference utility of AdaRefSR and \method on the three sets.} These sets provide one reference per image and no relevance levels, so we probe four conditions \jc{besides the null branch ($\refnull$)}. The conditions are Gaussian noise as in \cref{fig:collapse}, another image, the provided reference, and the ground truth as the oracle. \emph{Another image} is the ground truth of image $k+\lfloor n/2\rfloor \bmod n$ of the same set, so on Bird and Face it is another bird or another face. The results further reveal our improvements on these datasets.

\subsection{\jc{Qualitative results}}
\label{sec:supp-qual}
\begin{figure*}[t]
\centering
\includegraphics[width=\textwidth]{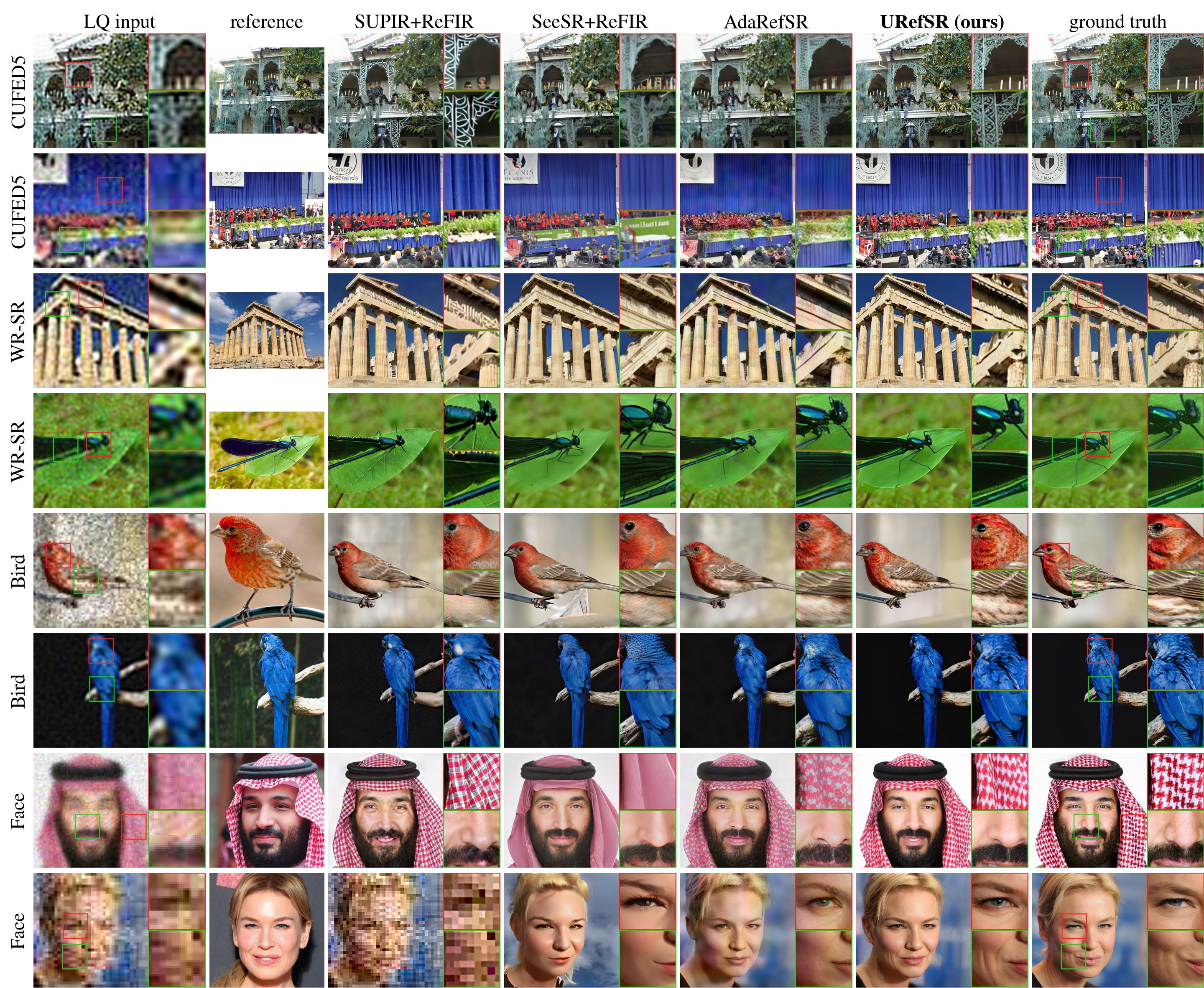}
\caption{\jc{\textbf{Qualitative comparison on further images}, arranged as in \cref{fig:qual-main}: the same reference for every method, two images per test set (real-world $\times4$). From top: CUFED5 007 and 093, WR-SR 060 and 048, Bird 15 and 53, Face 00118-2 and 00802-6. SUPIR+ReFIR turns the ironwork into a white maze (row~1) and writes characters on the frieze (row~3). SeeSR+ReFIR replaces the planter by a banner (row~2) and removes the checks of the headscarf (row~7). \method draws the lace of the ironwork, the ivy of the planter, the streaked belly of the finch (row~5) and the checks. On the last face, SUPIR+ReFIR keeps the pixel blocks of the input, and SeeSR+ReFIR and AdaRefSR draw a smooth cheek. \method draws the grey-blue eye of the reference and the folds beside the mouth.}}
\label{fig:supp-qual}
\end{figure*}

\begin{figure*}[t]
\centering
\includegraphics[width=\textwidth]{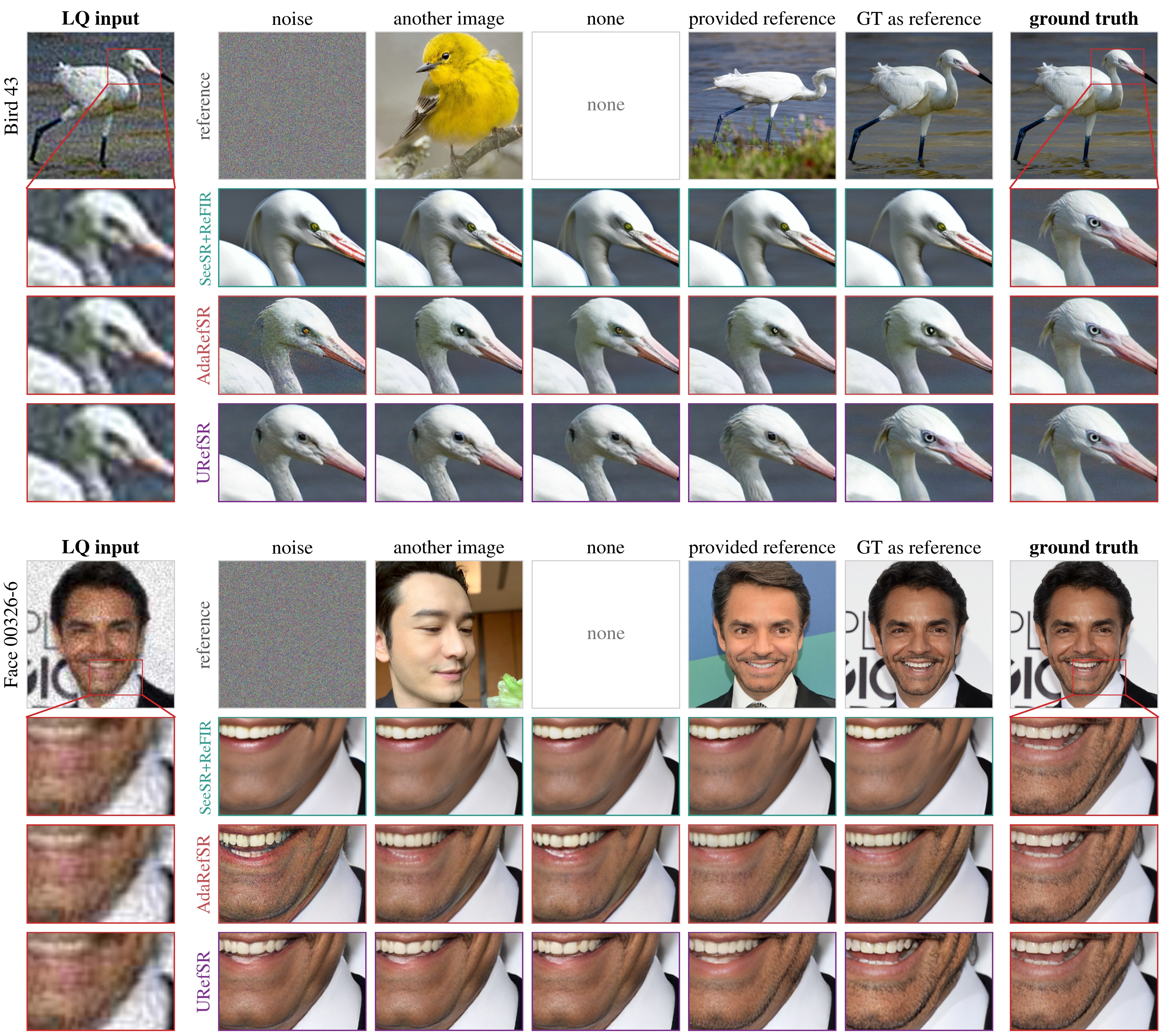}
\caption{\jc{\textbf{Reference sweep on Bird and Face} (Bird 43 and Face 00326-6), the counterpart of the example in \cref{fig:collapse}. Top row of each block: the reference given to every method, between the LQ input and the ground truth. The references are the four conditions of \cref{sec:supp-sets} and no reference. Rows below: the boxed region in the outputs of SeeSR+ReFIR, AdaRefSR and \method. SeeSR+ReFIR draws the same yellow eye and the same smooth chin with every reference. Noise corrupts the output of AdaRefSR, and the ground truth as reference still leaves its mouth closed. \method returns its null output for noise and for another image. It draws the head plumes and the stubble from the provided reference, and the pale eye and the open mouth from the ground truth.}}
\label{fig:supp-refs}
\end{figure*}

\jc{The observations of the main text hold on images that it does not show. \Cref{fig:supp-qual} repeats the comparison of \cref{fig:qual-main} on two further images of every test set. As there, the baselines fill ambiguous regions from their prior, whereas \method takes this content from the reference. \Cref{fig:supp-refs} repeats the reference sweep of \cref{fig:collapse} on Bird and Face. On both images, SeeSR+ReFIR returns the same detail for every reference, and noise corrupts AdaRefSR. \method changes its output only when the reference shows the same subject.}

\begin{table*}[t]
\centering
\footnotesize
\setlength{\tabcolsep}{4pt}
\caption{\textbf{Training seeds for \cref{tab:cufed5}.} The model of \cref{tab:cufed5} trained with three random seeds.}
\label{tab:seeds-noise}
\jc{\unskip
\begin{tabular}{@{}lcccccccccc@{}}
\toprule
Seed & PSNR$\uparrow$ & SSIM$\uparrow$ & LPIPS$\downarrow$ & FID$\downarrow$ & NIQE$\downarrow$ & MUSIQ$\uparrow$ & CLIPIQA$\uparrow$ & $U^{\mathrm{L1}}\uparrow$ & $U^{\mathrm{GT}}\uparrow$ & $U^{\mathrm{irr}}$ \\
\midrule
42 & 20.87 & 0.5928 & 0.2083 & 84.33 & 3.3838 & 69.62 & 0.5663 & 0.326 & 0.677 & 0.000 \\
43 & 20.87 & 0.5927 & 0.2080 & 85.34 & 3.3895 & 69.63 & 0.5671 & 0.326 & 0.677 & $-0.001$ \\
44 & 20.87 & 0.5929 & 0.2085 & 83.82 & 3.3967 & 69.47 & 0.5637 & 0.325 & 0.677 & $-0.001$ \\
\midrule
mean & 20.87 & 0.5928 & 0.2082 & 84.50 & 3.3900 & 69.57 & 0.5657 & 0.326 & 0.677 & $-0.001$ \\
s.d. & 0.003 & 0.0001 & 0.0002 & 0.78 & 0.0065 & 0.09 & 0.0018 & 0.0006 & 0.0001 & 0.0006 \\
\bottomrule
\end{tabular}}
\end{table*}

\section{\jc{Variation across training seeds}}
\label{sec:supp-seeds}
\jc{We evaluate the stability of our results across independent training runs with different random seeds. Across all experiments, performance varies little between seeds, and the relative ranking of methods remains consistent. These results support the reliability and reproducibility of our findings.}

\begin{table}[h]
\centering
\footnotesize
\setlength{\tabcolsep}{2.2pt}
\caption{\textbf{Training seeds for \cref{tab:ablation}.} The two baselines are trained with three random seeds (CUFED5, L1 reference). Columns as in \cref{tab:ablation}, whose baseline rows are the means; s.d.\ is the sample standard deviation over the three seeds. }
\label{tab:seeds-train}
\resizebox{\columnwidth}{!}{\jc{\unskip
\begin{tabular}{@{}lccccccc@{}}
\toprule
Training & Seed & PSNR$\uparrow$ & LPIPS$\downarrow$ & FID$\downarrow$ & $U^{\mathrm{L1}}\uparrow$ & $U^{\mathrm{GT}}\uparrow$ & $U^{\mathrm{irr}} \uparrow$\\
\midrule
\multirow{5}{*}{uniform sampling} & 42 & 20.32 & 0.2618 & 105.8 & 0.153 & 0.427 & -0.102\\
 & 43 & 20.33 & 0.2588 & 102.3 & 0.162 & 0.451 & -0.100\\
 & 44 & 20.32 & 0.2546 & 102.3 & 0.176 & 0.473 & -0.113\\
\cmidrule(l){2-8}
 & mean & 20.32 & 0.2584 & 103.5 & 0.164 & 0.450 & -0.105\\
 & s.d. & 0.01 & 0.0036 & 2.0 & 0.012 & 0.023 & 0.007\\
\midrule
\multirow{5}{*}{similarity-based selection} & 42 & 20.60 & 0.2360 & 93.8 & 0.236 & 0.621 & -0.079\\
 & 43 & 20.54 & 0.2361 & 95.2 & 0.236 & 0.619 & -0.086\\
 & 44 & 20.51 & 0.2357 & 94.0 & 0.237 & 0.620 & -0.084\\
\cmidrule(l){2-8}
 & mean & 20.55 & 0.2359 & 94.4 & 0.236 & 0.620 & -0.083 \\
 & s.d. & 0.04 & 0.0002 & 0.8 & 0.001 & 0.001 & 0.004\\
\midrule
\multirow{5}{*}{utility-based selection (ours)} & 42 & 20.87 & 0.2083 & 84.33 & 0.326 & 0.677 & 0.000 \\
 & 43 & 20.87  & 0.2080 & 85.34 & 0.326 & 0.677 & -0.001\\
 & 44 & 20.87  & 0.2085 & 83.82 & 0.325 & 0.677 & -0.001 \\
\cmidrule(l){2-8}
 & mean & 20.87  & 0.2082 & 84.50 & 0.326 & 0.677 & -0.001\\
 & s.d. & 0.00  & 0.0002 & 0.78 & 0.001 & 0.000 & 0.000\\

\bottomrule
\end{tabular}}}
\end{table}

\paragraph{\jc{Training stability.}}
\Cref{tab:seeds-noise} reports independently trained \method models with different random seeds. All metrics exhibit small variations, and the performance advantages of \method over existing methods remain consistent across runs.

\paragraph{\jc{Effect of utility-aware training.}}
\jc{\Cref{tab:seeds-train} reports independent training runs for uniform sampling, similarity-based selection, and utility-based selection (ours)(\cref{tab:ablation}). All methods show small variations across seeds, while utility-based selection consistently outperforms both baselines in reconstruction quality and reference utility. In particular, it achieves higher utility with relevant references while remaining robust to irrelevant ones, whereas both baselines exhibit negative utility under irrelevant references.}

\begin{table}[h]
\centering
\footnotesize
\setlength{\tabcolsep}{2.2pt}
\caption{\textbf{Training seeds for \cref{tab:lossweights}.} The three models of \cref{tab:lossweights}, each trained with three random seeds. The rows of \cref{tab:lossweights} are the means; s.d.\ is the sample standard deviation over the three seeds.}
\label{tab:seeds-rules}
\resizebox{\columnwidth}{!}{\jc{\unskip
\begin{tabular}{@{}lcccccccc@{}}
\toprule
Use of the scores & Seed & PSNR$\uparrow$ & SSIM$\uparrow$ & LPIPS$\downarrow$ & FID$\downarrow$ & $U^{\mathrm{L1}}\uparrow$ & $U^{\mathrm{GT}}\uparrow$ & $U^{\mathrm{irr}} \uparrow$ \\
\midrule
\multirow{5}{*}{weighted loss} & 42 & 20.822 & 0.5907 & 0.2087 & 85.89 & 0.3244 & 0.6747 & -0.006 \\
 & 43 & 20.826 & 0.5906 & 0.2090 & 85.52 & 0.3234 & 0.6748 & -0.005 \\
 & 44 & 20.831 & 0.5909 & 0.2089 & 84.83 & 0.3237 & 0.6743 & -0.005\\
\cmidrule(l){2-9}
 & mean & 20.826 & 0.5907 & 0.2089 & 85.41 & 0.3238 & 0.6746 & -0.005\\
 & s.d. & 0.004 & 0.0001 & 0.0002 & 0.54 & 0.0005 & 0.0002 & 0.001\\
\midrule
\multirow{5}{*}{soft sampling} & 42 & 20.852 & 0.5929 & 0.2101 & 86.02 & 0.3198 & 0.6748 & -0.003\\
 & 43 & 20.856 & 0.5928 & 0.2096 & 87.77 & 0.3215 & 0.6744 & -0.003\\
 & 44 & 20.853 & 0.5928 & 0.2101 & 85.87 & 0.3198 & 0.6742 & -0.003\\
\cmidrule(l){2-9}
 & mean & 20.854 & 0.5928 & 0.2099 & 86.55 & 0.3204 & 0.6745 & -0.003\\
 & s.d. & 0.002 & 0.0001 & 0.0003 & 1.06 & 0.0009 & 0.0003 & 0.000\\
\midrule
\multirow{5}{*}{hard sampling (ours)} & 42 & 20.868 & 0.5928 & 0.2083 & 84.33 & 0.3265 & 0.6767 & -0.001\\
 & 43 & 20.872 & 0.5927 & 0.2080 & 85.34 & 0.3259 & 0.6769 & -0.001\\
 & 44 & 20.873 & 0.5929 & 0.2085 & 83.82 & 0.3252 & 0.6768 & -0.001\\
\cmidrule(l){2-9}
 & mean & 20.871 & 0.5928 & 0.2082 & 84.50 & 0.3259 & 0.6768 & -0.001\\
 & s.d. & 0.003 & 0.0001 & 0.0002 & 0.78 & 0.0006 & 0.0001 & 0.000 \\
\bottomrule
\end{tabular}}}
\end{table}

\paragraph{\jc{Selection rules.}}
\Cref{tab:seeds-rules} reports independent training runs for different strategies of using the utility scores. All strategies show small variations across seeds and achieve comparable performance. Hard sampling consistently achieves the best LPIPS, FID, and reference utility, while maintaining competitive fidelity. These results further support the stability of utility-aware reference selection(\cref{tab:lossweights}).

\section{\jc{Reference utility: details}}
\label{sec:supp-utility}
\paragraph{Distances.} All distances compare the output with the ground truth on the full image at the ground-truth resolution, without border cropping. We first resize outputs of a different size bicubically. Fidelity is the pixel MSE of the RGB images in $[0,1]$. Perception is LPIPS~\cite{zhang2018lpips} with the AlexNet backbone. Edges are the MSE between the Sobel gradient-magnitude maps $\sqrt{g_x^2+g_y^2}$ of the luma channels $0.299R+0.587G+0.114B$ ($3{\times}3$ kernels, reflection padding).

\paragraph{Irrelevant references.} We generate all irrelevant references at the size of the ground truth with a fixed seed. Three of them are noise images. \emph{Gaussian}: i.i.d.\ $\calN(127.5,50^2)$ per pixel and channel, clipped to $[0,255]$. \emph{Uniform}: i.i.d.\ integers in $[0,255]$. \emph{Salt-and-pepper}: every pixel is black or white with probability $\frac12$.

The other four keep some statistics of the ground truth or none. \emph{Shuffled}: a random permutation of the ground-truth pixels, which keeps the color histogram. \emph{Phase-scrambled}: the per-channel Fourier magnitude of the ground truth with the phase of one real white-noise field. This image keeps the power spectrum and the mean color. \jc{\emph{Other scene}}: the ground truth of another CUFED5 image (image $i$ receives image $i+63 \bmod 126$). \emph{Black}: an all-zero image.

\paragraph{Bottom-5\% utility.}
For irrelevant references, a near-zero dataset-average utility may conceal gains on some images that offset degradation on others. To examine whether this average masks harmful effects, we report \emph{Bottom-5\% utility} ($\uparrow$), computed by sorting per-image utility in ascending order and averaging the lowest 5\% of values. URefSR achieves a mean utility of $-0.001$ and a Bottom-5\% utility of $-0.002$. Utility thus remains close to zero even on the lowest-utility subset, supporting robustness to irrelevant references beyond the dataset average.

\paragraph{Null branches and seeds.} Each method withholds the reference in its own way. For \method, the learned null token replaces every reference token. The model still computes the reference embedding, so the graph is the one used in training. ReFIR on SeeSR runs 50 steps with fusion scale $0.6$, as in its CUFED5 setting. Its null branch sets this scale to $0$, which yields plain SeeSR. \jc{ReFIR on SUPIR uses the same steps, fusion scale and null branch, which here yields plain SUPIR. It runs with empty captions in place of LLaVA captions and with half-precision weights, which fit a 24\,GB GPU.} For AdaRefSR, we skip the ReferenceNet pass and restore every transformer block of the SR U-Net to its forward pass without reference attention. For C$^2$-Matching and DATSR (official GAN checkpoints), we set the reference VGG feature maps to zero. \jc{iRAG conditions its diffusion model on an intermediate image from a TTSR~\cite{yang2020ttsr} restoration module. Only the texture search of this module reads the reference, so we set its attention map and its transferred textures to zero.}

\method re-seeds its start noise with the same seed for every image and condition, so the reference and null branches share $\epsilon$. ReFIR runs every condition as a separate pass over the same image order with the same seed.

\paragraph{\jc{Mirrored ground truth.}} \jc{The oracle is aligned with the target pixel by pixel, and the reference tokens carry the positional embedding of the image tokens (\cref{sec:arch}). A model could therefore reach a high oracle utility by copying the reference position by position, without finding any correspondence. We test this with a ground truth that is mirrored left to right, which keeps the content of the oracle and breaks its alignment (model of \cref{tab:cufed5}, CUFED5, noise seed 42). The mirrored ground truth reaches a perceptual utility of $0.657$, against $0.677$ for the ground truth and $0.326$ for the L1 reference, and a fidelity utility of $0.589$, against $0.613$ and $0.129$. It thus keeps $97\%$ and $96\%$ of the oracle utility, and its perceptual utility exceeds that of the L1 reference on 125 of the 126 images. The oracle utility therefore depends on the content of the reference and hardly on its alignment with the target.}

\section{\jc{Implementation details}}
\label{sec:supp-impl}
\paragraph{Architecture.} The text stream receives a fixed empty prompt, encoded once, and its pooled embedding conditions the modulation layers together with the time step. We initialize the reference patch embedding from the base one. The reference tokens share the weights of the image stream, and the model discards them before the output layer. The null token is zero-initialized, and the model computes the reference embedding in both branches, so the two branches share one computation graph. We widen the patch-embedding convolution from 16 to 32 input channels with zero-initialized weights, so training starts from the base model. We snap $t_p$ to the nearest node of the SD3 noise schedule.

\paragraph{Training objective.} The generator and the \mbox{discriminator heads minimize}
\begin{align}
\widehat{\calL}_G&=\frac1B\sum_{i=1}^{B}\Big[\big\|\hat I_i-I_i\big\|_2^2+\lambda_{p}\LPIPS(\hat I_i,I_i)\nonumber\\
&\qquad\qquad\qquad+\lambda_{g}\,\ell^{G}_{\mathrm{adv}}(\hat I_i)\Big],
\label{eq:total}
\end{align}
\begin{equation}
\widehat{\calL}_D=\frac1B\sum_{i=1}^{B}\Big[\ell^{D}_{\mathrm{adv}}(I_i,\hat I_i)+\tfrac{\gamma}{2}\big\|\nabla_{I_i}D(I_i)\big\|_2^2\Big].
\label{eq:dloss}
\end{equation}
The discriminator is a frozen DINOv2 ViT-S/14~\cite{oquab2024dinov2} with trainable convolutional heads~\cite{sauer2021projectedgan,sauer2024add}. We use the non-saturating logistic GAN loss with a lazy R1 penalty~\cite{mescheder2018r1,karras2020stylegan2}. We set $\lambda_g$ at every step from the ratio of the gradient norms of the reconstruction and adversarial terms with respect to $\hat z_x$~\cite{esser2021taming}. The discriminator heads are spectral-normalized convolutions on four intermediate layers of the frozen DINOv2, similar to projected and adversarial-distillation discriminators~\cite{sauer2021projectedgan,sauer2024add}. The discriminator sees only the decoded image, not the LQ input. \jc{The null replacement of \cref{sec:impl} is independent of the score.}

\paragraph{Evaluation.} We upsample the LQ input bicubically to the ground-truth size, rounded to a multiple of 16, and resize the reference to the same grid. On WR-SR, we instead resize the large references to $512{\times}512$, as in training. We compute PSNR and SSIM~\cite{wang2004ssim} on the Y channel, and all per-image metrics after cropping a 4-pixel border. FID~\cite{heusel2017fid} compares the folder of outputs with the folder of ground truths. We score all our rows with this protocol on the saved outputs.

\paragraph{Baselines.} The absolute numbers of \jc{the} baselines in \jc{\cref{tab:cufed5,tab:more,tab:more-full}} are those that AdaRefSR reports in its Table~1 on the same LQ inputs\jc{, except those of iRAG~\cite{lee2025irag}, which come from our reproduction with its official code and checkpoint (we resize the reference to the output size, as iRAG requires)}.

\paragraph{Training pool and test sets.} We check all four test sets for overlap with the retrieval pool, which includes every training target. For each test ground truth, we find the most similar training crop using the cosine similarity of DINOv2 class tokens. The maximum nearest-neighbor similarity is $0.616$ on CUFED5, $0.511$ on WR-SR, $0.363$ on Bird, and $0.608$ on Face. These results indicate no overlap between our retrieval pool and the test sets.

\Cref{alg:train} summarizes the training pipeline. \Cref{tab:impl} lists the hyper-parameters of both stages.
\begin{table}[h]
\centering\footnotesize
\caption{Hyper-parameters of \method.}
\label{tab:impl}
\begin{tabular}{@{}p{2.2cm}p{5.7cm}@{}}
\toprule
Backbone & SD3.5-medium MM-DiT (frozen) + LoRA (rank 32, $\alpha=32$) on the query, key, value and output projections of the joint attention and on both feed-forward layers, for both streams of every block \\
Trainable & LoRA, patch embedding widened from 16 to 32 input channels (new weights zero-initialized), reference patch embedding (initialized from the base one), reference type embedding, null token; 42.2M parameters \\
Text stream & fixed empty prompt, encoded once by CLIP-L, CLIP-G and T5-XXL (256 tokens) \\
VAE / resolution & frozen SD3.5 VAE; $512{\times}512$ target and reference in training \\
Degradation & second-order Real-ESRGAN pipeline with AdaRefSR's parameters, $\times4$, synthesized online: blur $\sigma\in[0.2,3]$ / $[0.2,1.5]$ (second blur w.p.\ 0.8), resize $[0.15,1.5]$ / $[0.3,1.2]$, Gaussian noise $\sigma\in[1,30]$ / $[1,25]$ or Poisson noise, JPEG quality $[30,95]$, final sinc filter w.p.\ 0.8; LQ resized back to $512{\times}512$; random horizontal flip \\
One-step noise level & $t_p=\sigma_p=0.43$, snapped to $0.4301$ (time step 430.1 of the SD3 schedule) \\
Retrieval & DINOv2 ViT-S/14 CLS embedding, cosine similarity; the $M=8$ most similar of the 65,722 crops of the training split, excluding the target's own photo, at most one crop per photo \\
\jc{Null reference} & $p_\refnull=0.15$, applied after the selection of the reference \\
Scorer $v_\phi$ & Stage~1 (EMA weights); one-step gap of \cref{eq:lk} with $K=8$ shared noises per target; about 6\,h on 7 GPUs for the 87,632 pool pairs \\
Reference selection & hard selection ($\beta\to\infty$ in \cref{eq:weight}) over the eight candidates of each target; the $\beta=6$ ablations use \jc{$s=0.035$, the 95th percentile of the gaps} \\
Losses & pixel MSE (weight 1), LPIPS-VGG $\lambda_p=2$; non-saturating GAN, $\lambda_g=0.5\cdot\|\nabla_{\hat z_x}\calL_{\mathrm{rec}}\|/\|\nabla_{\hat z_x}\calL_{\mathrm{adv}}\|$ per step; R1 $\gamma=1$ (mean over input dimensions), every 16 steps \\
Discriminator & frozen DINOv2 ViT-S/14 at $224{\times}224$, features of blocks 2, 5, 8 and 11; per-layer heads conv$1{\times}1$--GroupNorm--LeakyReLU--conv$3{\times}3$--LeakyReLU--conv$1{\times}1$ (128 channels, spectral norm); 0.79M parameters; unconditional \\
Optimization & AdamW; generator lr $10^{-4}$, $\beta=(0.9,0.999)$, weight decay $10^{-4}$; discriminator lr $10^{-4}$, $\beta=(0,0.99)$; constant lr after 500 warm-up steps; gradient clipping at 1; batch \jc{$2\times8$ GPUs} (RTX A5000)\jc{, 16 in total}; Stage~1: 10k iterations (9\,h), Stage~2: 35k iterations (31\,h); bf16 for the transformer, fp32 for VAE decoding, LPIPS, discriminator and R1 \\
Inference & EMA of the generator (decay 0.999); one forward pass, fixed seed per image \\
\bottomrule
\end{tabular}
\end{table}

\end{document}